\documentclass{article} %
\usepackage{iclr2027_conference,times}

\usepackage{amsmath,amsfonts,bm}

\usepackage[hidelinks]{hyperref}
\usepackage{url}
\usepackage{microtype}
\usepackage{booktabs}
\usepackage{amssymb}
\usepackage{graphicx}
\usepackage{multirow}
\usepackage{xcolor}
\usepackage{colortbl}
\usepackage{xspace}
\usepackage{placeins}

\newcommand{\spore}{\textsc{Spore}\xspace}
\newcommand{\SPORE}{\spore}
\title{\spore: Semantic-Aware Global Post-Training for Reusable Single-Cell Representations}
\newcommand{\loss}{\mathcal{L}}
\newcommand{\data}{\mathcal{D}}
\newcommand{\na}{\textsc{n/a}}
\definecolor{tablebestbg}{RGB}{235,244,170}
\newcommand{\tablebest}[1]{\cellcolor{tablebestbg}#1}
\newcommand{\tablesecond}[1]{\underline{#1}}
\newcommand{\tabcite}[1]{{\scriptsize\citep{#1}}}

\author{
  \textbf{Zhentao He}\textsuperscript{1} \quad
  \textbf{Yanzhe Lv}\textsuperscript{1} \quad
  \textbf{Lihua Zhang}\textsuperscript{2,*} \quad
  \textbf{Shanfeng Zhu}\textsuperscript{1,}\thanks{Corresponding authors.} \\
  \textsuperscript{1}Institute of Science and Technology for Brain-Inspired Intelligence, Fudan University \\
  \textsuperscript{2}School of Artificial Intelligence and School of Computer Science, Wuhan University \\
  \small\texttt{zthe25@m.fudan.edu.cn} \quad
  \texttt{zhanglh@whu.edu.cn} \quad \texttt{zhusf@fudan.edu.cn}
}

\iclrfinalcopy

\begin{document}

\maketitle
\lhead{}

\begin{abstract}
Pretrained single-cell foundation models encode broad biological variation, yet their representations are not explicitly organized to make cell identity, biological context, and gene semantics accessible for downstream use. We introduce \SPORE, a semantic-aware global post-training framework that adapts a pretrained single-cell foundation model once with heterogeneous biological supervision and yields a reusable checkpoint for deployment across studies and tasks. \SPORE couples gene-semantic embedding alignment, ontology-aware cell supervision, and structured biological-context alignment to expose complementary biological semantics across scales. We evaluate the resulting checkpoint without target-specific backbone fine-tuning across complementary tests of downstream transfer, representation structure, and direct semantic inference. Across controlled evaluations, \SPORE improves downstream transfer, makes biological information more accessible in frozen representations, and supports direct cell-type inference in new studies. These results support semantic-aware post-training as a means of organizing complementary biological semantics into a reusable single-cell representation.
\end{abstract}

\section{Introduction}

\begin{figure*}[t]
    \centering
    \includegraphics[width=\textwidth]{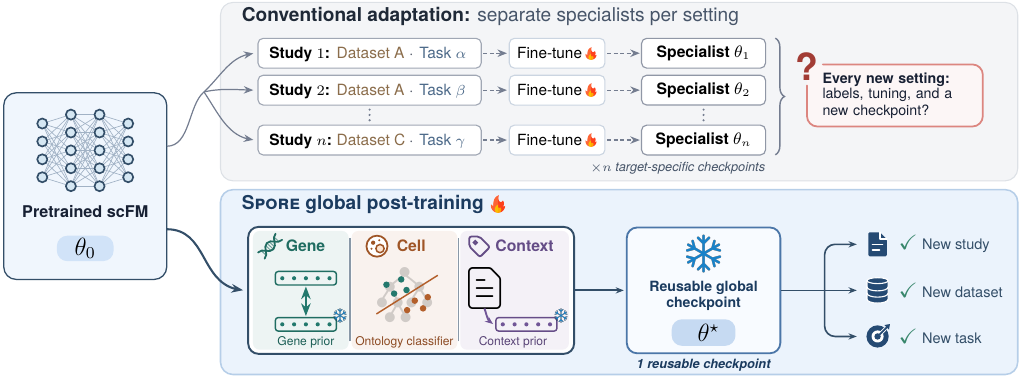}
    \caption{\textbf{One reusable checkpoint across studies and tasks.}
        Target-specific adaptation produces separate specialist checkpoints for
        individual study/task settings, whereas \spore{} globally post-trains a
        pretrained scFM once to obtain a reusable checkpoint.
        The same checkpoint supports lightweight task-specific readouts on frozen
        representations and direct semantic inference through the learned interfaces.
    }
    \label{ref-1}
\end{figure*}

Single-cell foundation models (scFMs) aim to provide reusable representations
across cell identity and state, disease-related phenotypes, biological
mechanisms, and perturbational responses~\citep{bunne2024}.
Recent scFMs are pretrained on large single-cell corpora using diverse learning objectives and biological priors~\citep{scgpt,geneformer,scfoundation,uce,transcriptformer}.
Yet large-scale pretraining does not by itself guarantee a representation that transfers readily across downstream settings~\citep{zeroshotscfoundation,denadel2026}. Recent work has explored biologically guided adaptation and parameter-efficient fine-tuning~\citep{cellrefine,scpeft}, but these approaches still target particular downstream settings, requiring separate adapted checkpoints or adapters (Figure~\ref{ref-1}). Freezing the backbone avoids repeated adaptation, but makes downstream performance depend more directly on the quality of the pretrained representation.
This motivates our central question: \emph{Can biological supervision improve a pretrained scFM once while preserving reuse across
studies and tasks?}

This tension points to a representation-learning challenge. A pretrained representation may encode cell identity, biological context, or gene
function while leaving these factors entangled or difficult for lightweight
downstream predictors to access~\citep{RepLeaRe2013,TheoryUsable}.
Prior work shows that biological supervision and external priors can explicitly
shape single-cell representations: scCello incorporates Cell Ontology structure
during foundation-model pretraining~\citep{sccello}; sciLaMA introduces external
gene-level priors~\citep{scilama}; and TEDDY uses tissue and disease annotations
as supervised pretraining signals~\citep{teddy}.
These approaches introduce semantic information during model construction or pretraining, while post-training offers a practical complement: existing checkpoints can incorporate evolving semantic resources without repeating corpus-scale pretraining or specializing to a target downstream task.

We therefore study a global reuse setting in which a pretrained scFM is post-trained once on a heterogeneous corpus and then reused across target studies and tasks without target-specific backbone adaptation. In this setting, \spore introduces supervision at three complementary semantic levels (gene, cell, and biological context) through gene-semantic alignment, ontology-aware cell supervision~\citep{cellontology}, and biological-context alignment, yielding a single reusable checkpoint. We evaluate both the resulting frozen representation and the semantic interfaces learned during post-training through downstream transfer, representation analysis, and direct semantic inference.

The contributions of this study are summarized as follows:

\begin{enumerate}
    \item We formulate semantic-aware global post-training as a reusable-representation setting, where a pretrained scFM is adapted once with biological supervision and the resulting checkpoint is reused across studies and tasks without target-specific backbone adaptation.

    \item We introduce \spore, a multi-level semantic post-training framework that jointly supervises gene semantics, ontology-aware cell identity, and biological context in a shared representation.

    \item Across transfer, representation analysis, and direct inference, \spore improves hierarchy-compatible cell-type transfer across all evaluated backbones and supports direct annotation on study-disjoint data, while improving the label-efficient accessibility of cell representations.
\end{enumerate}

\section{Related Work}

\paragraph{Single-cell foundation models and representation learning.}
scFMs incorporate biological structure into representation learning in
different ways:
scBERT, scGPT, Geneformer, and scFoundation learn representations primarily
from large-scale transcriptomic data through self-supervised or generative
objectives~\citep{scbert,scgpt,geneformer,scfoundation}. TEDDY and scCello introduce biological annotations or ontology structure during model training~\citep{teddy,sccello}, while UCE and TranscriptFormer incorporate gene- or protein-level priors~\citep{uce,transcriptformer}. Beyond foundation-model pretraining, SCimilarity uses metric learning to construct reusable cell representations for cross-study cell search~\citep{scimilarity}. These approaches provide complementary ways of incorporating biological structure into learned single-cell representations.

\paragraph{Post-training and adaptation.}
Recent work also adapts single-cell models after pretraining. CellRefine uses marker and ontology guidance before downstream fine-tuning, with particular attention to long-tailed cell populations and covariate shift~\citep{cellrefine}. scPEFT instead studies parameter-efficient adaptation of pretrained single-cell models for downstream tasks~\citep{scpeft}. Both modify pretrained models toward particular target settings; \spore instead performs a single global semantic post-training stage and reuses the resulting checkpoint without target-specific backbone adaptation.

\paragraph{Supervised cell annotation.}
Supervised cell annotation provides a complementary route to learning cell identity from labeled reference data. CellTypist and scTab learn supervised cell-type predictors from large annotated reference datasets~\citep{celltypist,sctab}, while HCE-scTab further incorporates Cell Ontology structure through hierarchical cross-entropy~\citep{hierarchical_ce}. These methods treat cell identity as the primary supervised endpoint; in \spore, ontology-aware cell supervision is one component of a broader reusable representation.

\paragraph{Evaluating reusable single-cell representations.}

Recent evaluations assess scFMs across multiple downstream tasks and transfer
settings~\citep{scfmbench,zeroshotscfoundation,liu2026}, showing that their
advantages over task-specific methods are neither uniform nor task-independent
\citep{zeroshotscfoundation,liu2026}. This motivates evaluating representation reuse across heterogeneous tasks rather than a single endpoint. Gene-function, regulatory-network, and perturbation benchmarks such as FRoGS
\citep{frogs}, universal GRN inference~\citep{universal_grn}, and
PertEval-scFM~\citep{perteval} further extend evaluation beyond cell identity.

\microtypesetup{activate=false}
\section{Methods}\label{ref-2}

\subsection{Problem Setup and Deployment Protocol}

We consider a pretrained single-cell foundation model $f_{\theta_0}$. For a
single-cell expression profile $x_i$, we write its cell-level and contextualized
gene-token representations as
\begin{equation}
    z_i^{(0)} = f_{\theta_0}^{\mathrm{cell}}(x_i),
    \qquad
    H_i^{(0)} = f_{\theta_0}^{\mathrm{gene}}(x_i).
\end{equation}

Global post-training uses a heterogeneous corpus
$\data_{\mathrm{global}}=\bigcup_{m=1}^{M}\data_m$ assembled from multiple
source studies or datasets. Each $\data_m=\{(x_i,y_i,s_i)\}_{i=1}^{N_m}$
contains human single-cell transcriptomic profiles $x_i$ together with
available cell-identity annotations $y_i$ and biological-context metadata
$s_i$, which may be partially observed. Using $\data_{\mathrm{global}}$ together with fixed auxiliary semantic resources
$\mathcal R_{\mathrm{sem}}$ for semantic supervision, a single global post-training stage adapts the
model and learns semantic interfaces $\phi$, yielding a
reusable global checkpoint
\begin{equation}
    \Theta^\star
    =
    (\theta^\star,\phi^\star)
    =
    \operatorname{PostTrain}
    \bigl(\theta_0,\data_{\mathrm{global}};\mathcal R_{\mathrm{sem}}\bigr).
\end{equation}

A downstream setting consists of a target dataset--task pair
$\mathcal S_j=(\data_j^{\mathrm{tar}},\mathcal T_j)$. The same checkpoint
$\Theta^\star$ is reused across such settings: changing
$\data_j^{\mathrm{tar}}$ corresponds to a new dataset, while changing
$\mathcal T_j$ corresponds to a new downstream task. No target-specific
backbone adaptation is performed. We evaluate this reuse through
frozen-feature transfer, where lightweight task-specific readouts may be fitted
on the fixed representation, and probe-free semantic inference, where the
learned semantic interfaces are used directly without fitting a target-specific
predictor. Full evaluation protocols and model-specific interfaces are given
in Appendices~\ref{ref-24}--\ref{ref-32}.

\subsection{Multi-Level Semantic Supervision}\label{ref-3}

\begin{figure*}[t]
    \centering
    \includegraphics[width=\textwidth]{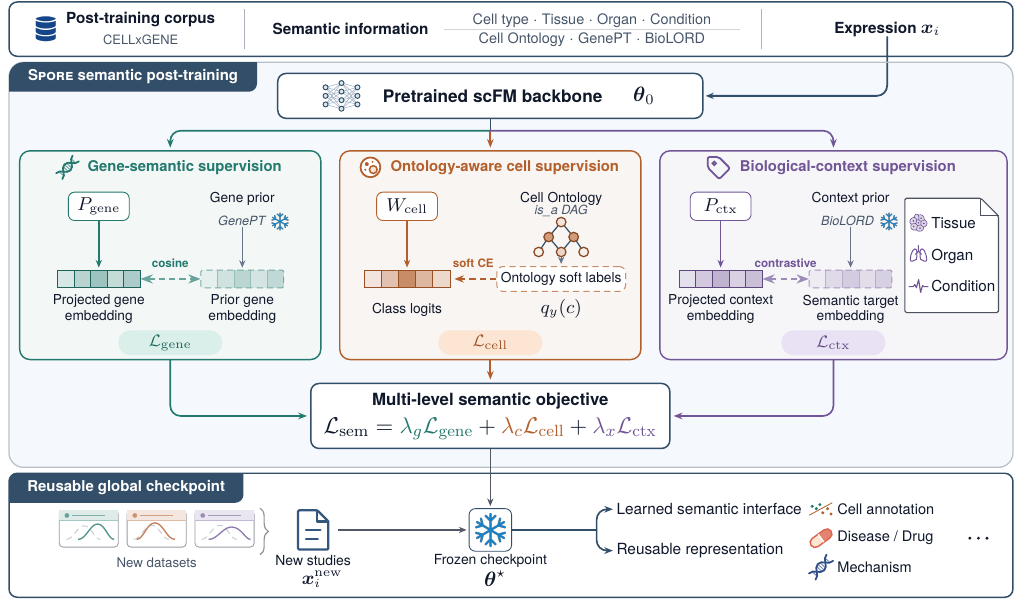}
    \caption{\textbf{Method overview.}
    \spore{} globally post-trains a shared scFM backbone with gene-semantic,
    ontology-aware cell-identity, and biological-context supervision,
    yielding one reusable checkpoint across downstream settings.}
    \label{ref-4}
\end{figure*}

To shape the reusable representation during global post-training, \spore{} uses three complementary supervision branches: gene-semantic alignment, ontology-aware cell identity, and biological-context alignment (Figure~\ref{ref-4}). 

\paragraph{Ontology-aware cell identity.}
For each cell with Cell Ontology label $y_i$, the cell-type head produces
logits $\ell_i\in\mathbb{R}^{|\mathcal C|}$ over the observed output classes
$\mathcal C$. We represent the Cell Ontology~\citep{cellontology}
\texttt{is\_a} relations as a directed acyclic graph
$G=(\mathcal V,\mathcal E)$, where $\mathcal C\subseteq\mathcal V$ and
intermediate ontology nodes are retained. Let
$\operatorname{Anc}^{+}(c)$ denote the set containing class $c$ and all of its
ancestors, and let $d_{\uparrow}(c,a)$ be the shortest upward path length from
$c$ to an ancestor $a$.

For a candidate output class $c\in\mathcal C$ and true label
$y\in\mathcal C$, we define the asymmetric common-ancestor cost
\begin{equation}
    \kappa_\beta(c,y)
    =
    \min_{a\in\operatorname{Anc}^{+}(c)\cap\operatorname{Anc}^{+}(y)}
    \left[
        \beta\,d_{\uparrow}(c,a)
        + d_{\uparrow}(y,a)
    \right],
    \qquad 0\leq\beta\leq 1.
\end{equation}
The coefficient $\beta$ controls the asymmetry between additional specificity
and loss of specificity. If the candidate class $c$ is a descendant of the
annotated label $y$, its additional specificity is weighted by $\beta$; if
$c$ is an ancestor of $y$, the lost specificity retains full cost. Because
Cell Ontology is a DAG with multiple inheritance, we minimize over all shared
ancestors rather than assuming a unique lowest common ancestor. The resulting
behavior for coarse, refining, and wrong-branch predictions is illustrated in
Appendix Figure~\ref{ref-14}.

We convert these costs into soft targets over the observed output classes.
For temperature $\tau>0$, the target probability assigned to candidate $c$ is
$q_y(c)\propto\exp[-\kappa_\beta(c,y)/\tau]$. The resulting Asymmetric
Ontology Soft-Label loss (AOSL) applies standard soft-label cross-entropy,
building on hierarchy-aware classification objectives
\citep{making_better_mistakes,hierarchical_ce}:
\begin{equation}
\begin{gathered}
q_y(c)
=
\frac{\exp[-\kappa_\beta(c,y)/\tau]}
     {\sum_{c'\in\mathcal C}\exp[-\kappa_\beta(c',y)/\tau]},
\\[2pt]
\mathcal{L}_{\mathrm{cell}}
=
-\frac{1}{B}\sum_{i=1}^{B}
 \sum_{c\in\mathcal C}
 q_{y_i}(c)\log p_{\theta,\phi}(c\mid x_i),
\qquad
p_{\theta,\phi}(c\mid x_i)
=
\operatorname{softmax}(\ell_i)_c.
\end{gathered}
\end{equation}
The cost and soft-target matrices are computed offline from a pinned ontology
release; ontology construction and implementation checks are reported in
Appendix~\ref{ref-12}.

\paragraph{Biological-context alignment.}
Let $s_i$ denote the canonicalized biological context of cell $i$, comprising
tissue, organ-level context, and disease or physiological state, instantiated from the CELLxGENE
\texttt{tissue}, \texttt{tissue\_general}, and \texttt{disease} fields.
Donor and dataset identifiers are excluded because they are not intended
semantic targets and may encode study-specific shortcuts.

We serialize $s_i$ into a fixed textual description and obtain its semantic
embedding with a frozen biomedical encoder $T$, writing $T(s_i)$
for the encoding of this description. In the primary configuration, $T$ is
BioLORD-2023~\citep{biolord2023}. A shared projector $P_{\mathrm{ctx}}$ maps
the current cell representation $z_i=f_\theta^{\mathrm{cell}}(x_i)$ into the
same semantic space:
\begin{equation}
    \hat e_i^{\mathrm{ctx}}
    =
    \operatorname{Normalize}\bigl(P_{\mathrm{ctx}}(z_i)\bigr),
    \qquad
    e_{s_i}^{\mathrm{ctx}}
    =
    \operatorname{Normalize}\bigl(T(s_i)\bigr).
\end{equation}

We consider two objectives over this shared semantic space. Cosine regression
aligns each cell with its positive context,
$\loss_{\mathrm{ctx}}^{\mathrm{cos}}
=B^{-1}\sum_{i=1}^{B}
[1-\cos(\hat e_i^{\mathrm{ctx}},e_{s_i}^{\mathrm{ctx}})]$.
Our primary contrastive context objective scores the positive target against 
a fixed bank of canonical context embeddings from the training split of the post-training corpus. Let
$\mathcal U_{\mathrm{train}}$ denote these contexts, with frozen embeddings
$e_u^{\mathrm{ctx}}$. Its objective is
\begin{equation}
    \loss_{\mathrm{ctx}}^{\mathrm{ctr}}
    =
    -\frac{1}{B}\sum_{i=1}^{B}
    \log
    \frac{
        \exp\!\left(
        \cos(\hat e_i^{\mathrm{ctx}},e_{s_i}^{\mathrm{ctx}})/\tau_c
        \right)
    }{
        \sum_{u\in\mathcal U_{\mathrm{train}}}
        \exp\!\left(
        \cos(\hat e_i^{\mathrm{ctx}},e_u^{\mathrm{ctx}})/\tau_c
        \right)
    }.
\end{equation}
The bank contains one embedding per unique training context, providing a fixed
candidate set across optimization steps. We use \(L_{\rm ctx}^{\rm ctr}\) by default; UCE uses \(L_{\rm ctx}^{\rm cos}\), with backbone-specific settings detailed in Appendix~\ref{ref-30}.

\paragraph{Gene-semantic alignment.}
For backbones exposing a trainable model-level gene representation, the
gene-semantic branch operates on this interface rather than on the
cell-specific contextualized token states $H_i$. Let
$\mathcal G_{\mathrm{sem}}$ contain the genes with both a validated
model-level representation $v_g$ and a frozen GenePT target
$r_g\in\mathbb R^{d_r}$~\citep{genePT}. At optimization step $t$, we sample
$S_t\subseteq\mathcal G_{\mathrm{sem}}$ with $|S_t|=M$.

A trainable projector maps each sampled gene representation into the semantic
prior space:
\begin{equation}
    \hat r_g
    =
    \operatorname{Normalize}\bigl(P_{\mathrm{gene}}(v_g)\bigr).
\end{equation}
We align the projected representation with its fixed semantic target using
normalized cosine regression:
\begin{equation}
    \loss_{\mathrm{gene}}
    =
    \frac{1}{|S_t|}
    \sum_{g\in S_t}
    \left[1-\cos(\hat r_g,r_g)\right].
\end{equation}
Unlike the cell and context objectives, this loss is defined over sampled gene
representations and is independent of the cells in the current expression
mini-batch. Prior coverage, normalization, and gene-row sampling are detailed
in Appendix~\ref{ref-16}.

\subsection{Joint Objective and Optimization}

The primary objective combines the three semantic branches:
\begin{equation}
    \loss_{\mathrm{sem}} =
    \lambda_{\mathrm{gene}}\loss_{\mathrm{gene}}
    +\lambda_{\mathrm{cell}}\loss_{\mathrm{cell}}
    +\lambda_{\mathrm{ctx}}\loss_{\mathrm{ctx}}.
    \label{ref-5}
\end{equation}
Each branch loss is averaged over its valid supervision units before weighting:
cell and context losses use valid cells, whereas the gene-semantic loss uses
sampled covered gene rows. Missing annotations mask the corresponding objective
rather than providing negative supervision. Branch-weight settings are
selected using the post-training validation split and fixed before downstream
evaluation; optimization schedules are reported in
Appendix~\ref{ref-24}.

The active objectives also depend on the gene interface exposed by each
backbone. Geneformer, scCello, and TEDDY-G use the full three-branch objective.
For UCE and TF-Sapiens, we use the cell and context objectives only and set
$\lambda_{\mathrm{gene}}=0$, because their native gene interfaces are fixed
ESM-derived vocabulary embeddings rather than the trainable model-level gene
representations targeted by the GenePT alignment. This preserves the same
semantic post-training framework while respecting the native representation
interface of each backbone.

\paragraph{Two-stage semantic post-training.}
Training separates semantic-interface initialization from representation
adaptation. In Stage~1, the pretrained backbone is frozen and the semantic
interfaces $\phi$ are trained on its fixed representations. In Stage~2, these
interfaces are initialized from Stage~1 and jointly optimized with the
trainable model parameters:
\begin{equation}
\begin{gathered}
    \phi^{(1)}
    =
    \arg\min_{\phi}
    \loss_{\mathrm{sem}}(\theta_0,\phi),
    \\[2pt]
    (\theta^\star,\phi^\star)
    =
    \arg\min_{\theta,\phi}
    \loss_{\mathrm{sem}}(\theta,\phi),
    \qquad
    (\theta,\phi)_0
    =
    (\theta_0,\phi^{(1)}).
\end{gathered}
\end{equation}
Trainable model parameters use a smaller learning rate than the semantic
interfaces. Geneformer, scCello, and TEDDY-G use full-model adaptation in
Stage~2. UCE updates only the top eight backbone layers while keeping its
gene-embedding interface frozen, whereas TF-Sapiens uses low-learning-rate
full-backbone adaptation with its gene-embedding interface frozen.
Parameter groups, learning rates, and checkpoint details are reported in
Appendix~\ref{ref-24}.

\section{Experiments}

We evaluate whether global semantic post-training improves reuse without
target-specific backbone adaptation. We consider frozen transfer across backbones and tasks, representation geometry
and low-label accessibility, direct inference with the learned cell-identity interface on new
studies, and supervision comparisons that examine which branches support
transfer. Evaluation protocols and additional results appear in
Appendices~\ref{ref-32}--\ref{ref-43}.

\subsection{Frozen Downstream Transfer}

We post-train five representative backbones spanning diverse pretraining designs (Geneformer, scCello, TEDDY-G, UCE, and TranscriptFormer-Sapiens; see Appendix~\ref{ref-27}). Post-training uses the training partition of a donor-split 100k-cell human CELLxGENE Census LTS 2025-11-08 \citep{cellxgene}, with held-out donors used for cell-type evaluation. One selected checkpoint for each backbone is frozen and reused across all applicable tasks in Table~\ref{ref-6}, with matched downstream readouts, splits, and protocols for frozen and post-trained models.

The tasks span cell-type transfer, Cancer-Finder and drug sensitivity
\citep{scfmbench}, tissue-specificity prediction~\citep{frogs}, UGRN inference
\citep{universal_grn}, and Norman perturbation prediction~\citep{perteval},
using hAcc, AUROC, AUC, accuracy, AUPRC, and PertEval Norman\_1
$\Delta$AUSPC ($10^{-2}$), respectively. Cell-type hAcc accepts either the
reference label or a valid Cell Ontology descendant; full protocols, additional metrics, and per-task results are
reported in Appendix~\ref{ref-32} and
Tables~\ref{ref-48}--\ref{ref-67}.

\begin{table}[!thbp]

\caption{\textbf{Frozen downstream transfer.}
Boldface scores denote improvements over the paired frozen backbone; shading and
underlining mark the best and second-best results in the table.
Additional task-specific references are reported in
Table~\ref{ref-45}.
$^\dagger$ UCE and TF-Sapiens use cell and context supervision only, with
their native fixed ESM-derived interfaces retained for gene-level tasks.}

\label{ref-6}

\begin{center}\small

\resizebox{\linewidth}{!}{%
\begin{tabular}{@{}llcccccc@{}}

\toprule

\textbf{Method} & \textbf{Setting}
& \textbf{Cell type $\uparrow$}
& \textbf{Cancer $\uparrow$}
& \textbf{Drug sens. $\uparrow$}
& \textbf{Tissue spec. $\uparrow$}
& \textbf{UGRN $\uparrow$}
& \textbf{Perturb. $\uparrow$} \\

\midrule

\textbf{Simple non-FM baseline}
& task-specific
& 0.778 & 0.735 & 0.631 & 0.353 & \na{} & 0.092 \\

\midrule

\textbf{scGPT} \tabcite{scgpt}
& frozen
& 0.772 & 0.555 & \tablebest{0.793} & 0.769 & 0.677 & 0.039 \\

\textbf{scFoundation} \tabcite{scfoundation}
& frozen
& 0.654 & \tablebest{0.806} & 0.726 & 0.319 & 0.622 & 0.078 \\

\midrule

\multirow{2}{*}{\textbf{Geneformer} \tabcite{geneformer}} 
& frozen
& 0.649 & 0.684 & 0.592 & \tablesecond{0.803} & 0.677 & -0.058 \\

& \textbf{\spore{} PT}
& \textbf{0.822}
& \textbf{0.743}
& \textbf{0.692}
& \tablebest{\textbf{0.814}}
& 0.675
& \textbf{-0.028} \\

\addlinespace[2pt]

\multirow{2}{*}{\textbf{scCello} \tabcite{sccello}}
& frozen
& 0.747 & 0.773 & 0.629 & 0.613 & 0.661 & -0.013 \\

& \textbf{\spore{} PT}
& \textbf{0.833}
& \textbf{0.787}
& \textbf{0.651}
& \textbf{0.633}
& 0.661
& \textbf{-0.010} \\

\addlinespace[2pt]

\multirow{2}{*}{\textbf{TEDDY-G} \tabcite{teddy}}
& frozen
& 0.665 & 0.734 & 0.650 & 0.576 & 0.676 & -0.053 \\

& \textbf{\spore{} PT}
& \textbf{0.824}
& \textbf{0.748}
& \tablesecond{\textbf{0.750}}
& \textbf{0.627}
& \textbf{0.680}
& \textbf{-0.003} \\

\addlinespace[2pt]

\multirow{2}{*}{\textbf{UCE} \tabcite{uce}}
& frozen
& 0.839 & 0.797 & 0.547 & 0.563 & \tablesecond{0.703} & 0.077 \\

& \textbf{\spore{} PT}$^\dagger$
& \tablesecond{\textbf{0.874}}
& \tablesecond{\textbf{0.799}}
& 0.523
& 0.563
& \tablesecond{0.703}
& \textbf{0.087} \\

\addlinespace[2pt]

\multirow{2}{*}{\textbf{TF-Sapiens} \tabcite{transcriptformer}}
& frozen
& 0.871 & 0.726 & 0.535 & 0.525 & \tablebest{0.710} & \tablesecond{0.152} \\

& \textbf{\spore{} PT}$^\dagger$
& \tablebest{\textbf{0.894}}
& \textbf{0.777}
& \textbf{0.552}
& 0.525
& \tablebest{0.710}
& \tablebest{\textbf{0.156}} \\

\bottomrule

\end{tabular}}

\end{center}

\end{table}

Across all five paired backbones, post-training improves cell-type hAcc and
Cancer-Finder AUROC, while drug-sensitivity AUC improves for four
(Table~\ref{ref-6}). Cancer-Finder and drug sensitivity are not
direct post-training objectives, making these gains evidence of transfer
beyond the supervised semantic targets. Tissue specificity improves for the three
backbones with active GenePT alignment, whereas UGRN changes little and
perturbation performance is largely preserved. Overall, the clearest gains
are on cell-level transfer, especially cell type and Cancer-Finder, while
gene-level, regulatory, and perturbation results are more mixed.

All five post-trained backbones outperform the simple non-FM references on
cell type, Cancer-Finder, and tissue specificity, and three do so on drug
sensitivity. Stronger task-specific baselines give a more mixed picture:
several \spore{} backbones exceed scVI ($0.765$ AUROC) on Cancer-Finder,
whereas FRoGS-ArchS4 remains higher than the best tissue-specificity result
($0.859$ vs.\ $0.814$; Table~\ref{ref-45}). Model size alone
also does not track these results closely. After post-training, the
10M-parameter Geneformer and scCello are competitive with much larger
backbones on several tasks.

Geneformer gives a concrete example of checkpoint reuse: the same checkpoint
raises hAcc from $0.649$ to $0.822$, Cancer AUROC from $0.684$ to $0.743$,
and drug-sensitivity AUC from $0.592$ to $0.692$. We use this backbone for
the representation analysis below.

The task-specific pattern also depends on which representation is evaluated.
Cancer-Finder and drug sensitivity use frozen cell embeddings, whereas
tissue specificity and UGRN use model-level gene representations. UCE and
TF-Sapiens retain their fixed ESM-derived gene interfaces because their
\spore{} configurations omit GenePT alignment, so their gene-level scores
are unchanged.
Further evidence of representation reuse comes from study-disjoint frozen-feature transfer, complemented by improved classification and retrieval of cell types absent from global post-training supervision (Appendix~\ref{ref-47}; Tables~\ref{ref-50}--\ref{ref-55}; Figures~\ref{ref-53}--\ref{ref-54}).

\subsection{Representation Accessibility and Geometry}

\begin{figure}[!b]
\centering
\includegraphics[width=\linewidth]{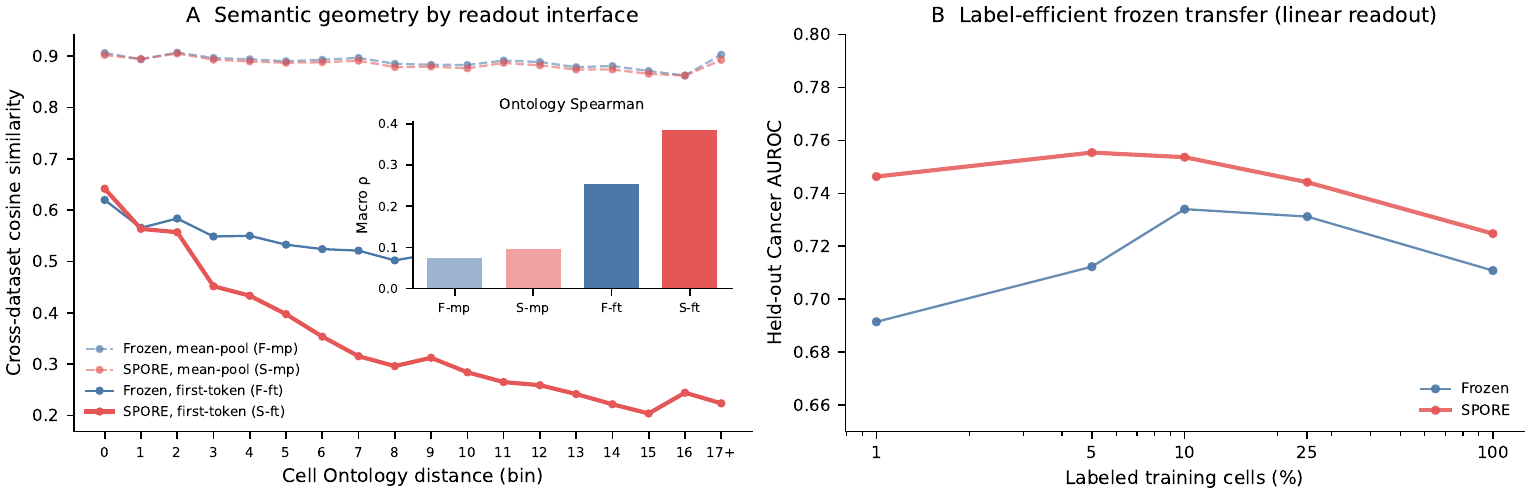}
\caption{\textbf{Matched Geneformer representation analysis.}
(A) Cross-dataset cosine similarity versus Cell Ontology distance for
first-token and mean-pool readouts; the inset reports macro Spearman $\rho$
between cosine similarity and negative ontology distance.
(B) Held-out Cancer-Finder AUROC of a linear readout across increasing label
fractions; points report the mean across four held-out domains.}
\label{ref-7}
\end{figure}

We next examine how post-training changes the frozen Geneformer representation
under a matched comparison. The frozen and post-trained models use the same
6-layer, 256-dimensional backbone family and identical extraction interfaces,
so the comparison isolates the effect of post-training rather than architecture
or representation dimensionality
(Figure~\ref{ref-7}).

We first examine cross-dataset representation geometry. Within each of 39 tissue
strata, we compare pairwise embedding similarity with negative Cell Ontology distance and
macro-average the resulting Spearman correlations across tissues. At the
first-token readout used for downstream transfer, macro Spearman $\rho$
increases from $0.255$ to $0.386$, indicating a stronger correspondence between
embedding geometry and ontology structure across datasets. In contrast, the
mean-pool control changes only from $0.075$ to $0.097$. This interface contrast
suggests that the change is concentrated in the representation actually used
for downstream transfer rather than appearing uniformly across pooling choices.

We next test how readily task-relevant information can be extracted across
downstream label budgets. A linear Cancer-Finder readout is trained on
increasing fractions of the available labels and evaluated on the same four
held-out domains. The post-trained representation achieves higher held-out
AUROC at every label fraction, with the largest gain, $0.055$, at $1\%$ labels.
The geometry and label-efficiency analyses therefore provide complementary
views of representation reuse: one measures cross-dataset biological
organization, while the other measures how readily a simple readout can recover
task-relevant signal, especially under limited supervision. Numerical endpoints
and full protocols are reported in Table~\ref{ref-69} and
Appendix~\ref{ref-32}.

Complementing these analyses, we assessed whether post-training preserves continuous developmental structure using reference diffusion pseudotime. Trajectory-conservation scores improve on Oetjen erythroid differentiation (three-sample mean: 0.7212 to 0.7668) and show a modest increase on Ranzoni Smart-Seq2 fetal hematopoiesis (11 eligible samples: 0.5633 to 0.5690; Appendices~\ref{ref-93}--\ref{ref-96}, Tables~\ref{ref-95} and~\ref{ref-98}, Figures~\ref{ref-94}--\ref{ref-99}).

\subsection{Probe-Free Semantic Inference}

The learned ontology head provides cell identities directly without a
target-specific classifier or backbone update. We evaluate donor-held-out ID
cells and 10,500 cells from 11 temporally screened, study-disjoint OOD
studies, with no dataset-ID, collection-ID, or normalized-DOI overlap with
post-training data. ID hMacro-F1 uses the fixed 164-class candidate universe;
OOD hMacro-F1 averages over the 56 reference classes observed in the held-out
studies. Cohort construction and metric definitions are given in
Appendix~\ref{ref-41}.

\begin{table*}[!h]
\caption{\textbf{Direct cell-type inference on donor-held-out and
study-disjoint cells.}
All methods use frozen interfaces. hAcc and hMacro-F1 are hierarchy-compatible;
hF measures ancestor overlap and LCAE measures symmetric ontology displacement
among strict errors (lower is better).}
\label{ref-8}
\centering\small
\setlength{\tabcolsep}{3pt}
\begin{tabular*}{\linewidth}{@{\extracolsep{\fill}}lcccccccc@{}}
\toprule
& \multicolumn{4}{c}{Donor-held-out ID}
& \multicolumn{4}{c}{Study-held-out OOD} \\
\cmidrule(lr){2-5}\cmidrule(lr){6-9}
Method
& hAcc $\uparrow$
& hMacro-F1 $\uparrow$
& hF $\uparrow$
& LCAE $\downarrow$
& hAcc $\uparrow$
& hMacro-F1 $\uparrow$
& hF $\uparrow$
& LCAE $\downarrow$ \\
\midrule
CellTypist & 0.6930 & 0.5305 & 0.9302 & 2.7920 & 0.5538 & 0.4755 & 0.8039 & 3.7314 \\
scTab--Linear & 0.7492 & 0.6021 & 0.9390 & 2.8564 & 0.5671 & 0.4694 & 0.8318 & 3.3042 \\
scTab--MLP & 0.7714 & 0.6102 & 0.9414 & \underline{2.7766} & 0.6093 & 0.5259 & 0.8360 & 3.3674 \\
scTab--TabNet & 0.7567 & 0.5955 & 0.9373 & 2.9303 & 0.5894 & 0.4800 & 0.8093 & 3.8482 \\
HCE-scTab TabNet & 0.8668 & \underline{0.6489} & 0.8920 & 2.8874 & \underline{0.6531} & \underline{0.5877} & 0.7862 & 3.9444 \\
\midrule
\spore{}--Geneformer & 0.8404 & 0.5359 & 0.9263 & 2.9274 & 0.6025 & 0.5030 & 0.8330 & 3.4205 \\
\spore{}--UCE & \underline{0.8852} & 0.6428 & \textbf{0.9695} & 3.1903 & 0.6150 & 0.5281 & \textbf{0.8593} & \underline{3.1240} \\
\spore{}--TF-Sapiens & \textbf{0.9087} & \textbf{0.6688} & \underline{0.9660} & \textbf{2.7515} & \textbf{0.6623} & \textbf{0.5912} & \underline{0.8560} & \textbf{2.9577} \\
\bottomrule
\end{tabular*}
\end{table*}

\begin{figure}[!b]
  
  \centering
  \includegraphics[width=\textwidth,height=3.2in,keepaspectratio]{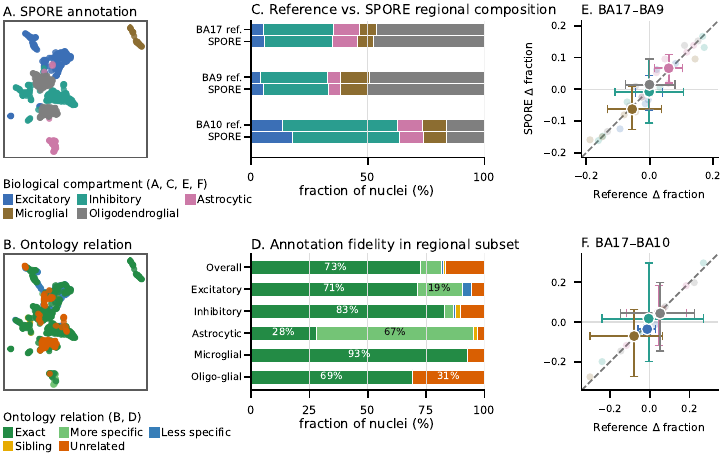}
  \caption{\textbf{Direct annotation preserves donor-paired regional composition
  in a held-out developing human neocortex atlas.}
  (A) SPORE-predicted biological compartments and (B) prediction--reference
  ontology relations on the same UMAP. (C) Reference and SPORE regional fractions.
  (D) Ontology-relation breakdown in the regional subset. (E--F) Donor-paired
  BA17--BA9 and BA17--BA10 contrasts, respectively. Faint points denote
  donor--compartment contrasts; large circles, equal-weight means across donors.
  Bars show donor-bootstrap 95\% CIs (horizontal: reference; vertical: SPORE).}
  \label{ref-9}
\end{figure}

\spore{}--TF-Sapiens achieves the highest hAcc and hMacro-F1 among the
compared methods on both ID and OOD cells
(Table~\ref{ref-8}), with hAcc of $0.909$ and $0.662$ versus
$0.867$ and $0.653$ for HCE-scTab TabNet. \spore{}--UCE has the highest
ancestor-overlap hF, while \spore{}--TF-Sapiens has the lowest LCAE.
Appendix~\ref{ref-71} provides further direct-inference audits, including reference-side error analyses (Tables~\ref{ref-72}--\ref{ref-73}) and a study-disjoint comparison of Full \spore{} and ontology-only post-training (Table~\ref{ref-75}).

\label{ref-10}

As a downstream case, we test whether direct annotations preserve regional
cell composition in a held-out developing human neocortex atlas
\citep{neocortex}. The fine-area subset contains 699 nuclei from 13 donors
with BA17, BA9, or BA10 labels. Without target-specific fitting, predictions
are collapsed into five prespecified biological compartments for regional
comparison (Figure~\ref{ref-9}). Before aggregation, direct
annotation reaches $72.7\%$ exact and $81.7\%$ descendant-compatible accuracy.

Donor-matched regional contrasts remain closely aligned with the study
annotations: BA17--BA9 has six paired donors, Pearson $r=0.980$, and mean
absolute error (MAE) $0.009$; BA17--BA10 has three paired donors, $r=0.945$,
and MAE $0.012$ (Figure~\ref{ref-9}E--F). Despite differences in
cell-level ontology granularity, direct annotations preserve the regional
composition signal after aggregation. Full sample accounting, bootstrap
intervals, and paired results are reported in
Appendix~\ref{ref-87}.

\FloatBarrier

\subsection{Supervision Ablations and Data Efficiency}

We next examine how the supervision branches contribute to frozen transfer on
Geneformer. Table~\ref{ref-11} compares the joint \spore{}
objective with flat cell supervision, ontology-aware cell supervision, context
supervision, and a gene-semantic control under the same downstream tasks and
splits. The Gene semantic condition trains only the gene vocabulary and projector,
isolating gene-semantic alignment from broader backbone adaptation.

\begin{table}[htbp]
\caption{\textbf{Supervision-component comparison on Geneformer.} Bold
entries indicate improvements of \spore{} over Frozen; shading and underlining
denote the best and second-best results in each task, respectively.}
\label{ref-11}
\begin{center}\small
\setlength{\tabcolsep}{3pt}
\begin{tabular*}{\linewidth}{@{\extracolsep{\fill}}lcccccc@{}}
\toprule
Task & Frozen & Cell (flat) & Cell (ontology) & Context & Gene semantic & \spore{} \\
\midrule
Cell type (hAcc) & 0.649 & 0.795 & \tablesecond{0.821} & 0.807 & 0.665 & \tablebest{\textbf{0.822}} \\
Cancer (AUROC) & 0.684 & 0.729 & \tablesecond{0.742} & 0.738 & 0.673 & \tablebest{\textbf{0.743}} \\
Drug sensitivity (AUC) & 0.592 & 0.660 & 0.687 & \tablebest{0.716} & 0.655 & \tablesecond{\textbf{0.692}} \\
Tissue spec. (Acc.) & 0.803 & \tablebest{0.881} & \tablesecond{0.864} & \tablebest{0.881} & 0.847 & \textbf{0.814} \\
UGRN (AUPRC) & \tablesecond{0.677} & 0.674 & \tablesecond{0.677} & \tablebest{0.679} & \tablesecond{0.677} & 0.675 \\
\bottomrule
\end{tabular*}
\end{center}
\end{table}

The comparison first isolates the contribution of ontology-aware cell
supervision. Relative to Cell (flat), Cell (ontology) increases hAcc from
$0.795$ to $0.821$ and Cancer AUROC from $0.729$ to $0.742$, while the joint
configuration reaches $0.822$ and $0.743$. Other branches favor different
readouts: Context gives the highest drug-sensitivity AUC ($0.716$), whereas
the Gene semantic projector-only control raises tissue-specificity accuracy from the
frozen $0.803$ to $0.847$. Although individual supervision branches perform better on some tasks, the joint checkpoint achieves the highest cell-type and cancer scores while improving four of the five displayed endpoints over Frozen.

We further conducted leave-one-objective-out controls on Geneformer to assess the contribution of each objective within joint training (Appendix~\ref{ref-77}, Table~\ref{ref-78}). Removing Cell reduces cell-type hAcc from $0.822$ to $0.771$ and Cancer-Finder AUROC from $0.743$ to $0.721$, whereas removing Gene or Context reduces Gene--Tissue accuracy from $0.814$ to $0.783$ or $0.797$, respectively. These results show distinct, task-dependent contributions of the three supervision objectives.

We also examined pairwise gradient interactions at the Full \spore{} checkpoint across 32 fixed training batches (Appendix~\ref{ref-77}, Figure~\ref{ref-79}). Cell--Context gradients show weak positive mean alignment (cosine 0.1032), whereas Cell--Gene and Context--Gene gradients are nearly orthogonal on average (cosines 0.000020 and $-0.000139$, respectively). The three pairwise cosine similarities are negative in 8, 18, and 18 batches, respectively.

Finally, we examine the amount of post-training data under a fixed 2,000-step budget.
Cell hAcc increases across the nested $1\%$--$100\%$ subsets, exceeding the
frozen reference at $10\%$ ($0.679$ versus $0.649$) and reaching $0.778$ at
$100\%$. Cancer AUROC increases from $0.674$ at $1\%$ to $0.716$ at
$100\%$ and exceeds its frozen reference from $3\%$ onward,
whereas drug-sensitivity AUC varies across fractions. Thus the endpoints
respond differently to additional post-training data under fixed compute, with
the clearest data-efficiency trend in ontology-compatible cell identity
(Appendix~\ref{ref-42}, Table~\ref{ref-81}).
Appendix~\ref{ref-82} reports an auxiliary
one-at-a-time sensitivity analysis over the context and gene loss weights and
the backbone learning rate.

\section{Conclusion}

\spore{} studies semantic-aware global post-training for reusable single-cell
representations. Across multiple backbones, it improves hierarchy-compatible cell-type transfer, cancer and drug-sensitivity performance while largely preserving performance on other evaluated tasks. Further experiments demonstrate improved frozen-feature transfer across independent studies and generalization to cell types absent from post-training supervision.
Representation analyses show improved cross-dataset ontology organization and low-label
accessibility, while the learned ontology interface supports direct cell-type inference.

Our evaluation focuses on human transcriptomic data and depends on the quality
of biological annotations and semantic resources. More broadly, the results
motivate a representation-centric view of scFM development: beyond model or
pretraining-data scale, an important question is which biological information
should shape the representation, when it should be introduced, and how
different supervision signals affect downstream transfer. Understanding the
relationship among pretraining, semantic post-training, representation geometry,
and downstream transfer may be as important as further scaling, and may guide
extensions across species, modalities, and richer supervision.

\subsection*{AI Use Statement}

In this work, we used generative AI tools to provide
feedback on research methodology and experiments, implement methods, assist with
translation, clean and reformat datasets, and interpret results. 

We did not use generative AI tools to help develop theoretical models or conceptual
frameworks, formulate mathematical claims, or propose or refine research
hypotheses. Research hypotheses and the final methodological decisions and
scientific interpretations were determined by the authors. 

Generating synthetic datasets, providing critical ingredients for proving
mathematical claims, assisting in the writing of proofs, and qualitative or thematic
data analysis were not applicable to this work.

Additionally, we used generative AI tools for brainstorming, sourcing and
searching for information, identifying relevant literature, drafting portions
of the manuscript, editing the manuscript for readability, and creating or
editing software code. We reviewed all AI-assisted work. For literature discovery, generative
AI tools provided candidate references and search suggestions; the
authors independently searched for, carefully read, critically
evaluated, and selected the cited works against the original sources.
AI-assisted code was reviewed and tested for correctness. All
AI-assisted manuscript text was reviewed, verified, and revised
sentence by sentence by the authors, who determined the final wording.
Research hypotheses, final methodological decisions, and scientific
interpretations were determined by the authors. We take responsibility
for the final content of this work, including text, claims, and
artifacts produced with the aid of generative AI.

\subsection*{Ethics Statement}

This work relies exclusively on publicly released, de-identified single-cell
datasets and does not involve the collection of new biological samples or
participant-level data. The resulting models are intended solely for research
use and should not be interpreted as clinical diagnostic systems.

\subsection*{Reproducibility Statement}
The proposed objectives and training protocol are specified in
Section~\ref{ref-2} and
Appendices~\ref{ref-12}--\ref{ref-24}.
Appendix~\ref{ref-32} defines the benchmark tasks and metrics, while
Appendices~\ref{ref-17}--\ref{ref-24} record
preprocessing, splits, optimization settings, external-resource provenance,
and model-specific interfaces; supplementary results are provided in
Appendix~\ref{ref-43}.

The source code is available at \url{https://github.com/ZhuLab-Fudan/SPORE},
including reference YAML configurations for post-training all evaluated
backbones, scripts for downstream evaluation and result collection, and
instructions for setting up the environment.

Public datasets and pretrained checkpoints are obtained from their original
providers and are not redistributed; large derived embeddings and trained
checkpoints are likewise not included in the code repository.
Appendices~\ref{ref-17}--\ref{ref-32} and the code README
document the external resources, experimental settings, and evaluation
procedures for reconstructing the pipeline.

\clearpage
\appendix
\setcounter{figure}{0}
\renewcommand{\thefigure}{A\arabic{figure}}
\renewcommand{\theHfigure}{appendix.A\arabic{figure}}
\setcounter{table}{0}
\renewcommand{\thetable}{A\arabic{table}}
\renewcommand{\theHtable}{appendix.A\arabic{table}}
\setcounter{section}{0}
\renewcommand{\thesection}{\Alph{section}}
\renewcommand{\thesubsection}{\thesection.\arabic{subsection}}

\section*{\LARGE Appendix}
\section*{Contents}
\begingroup
\setcounter{tocdepth}{3}
\hypersetup{hidelinks}
\contentsline {section}{\numberline {\getrefnumber {ref-12}}Semantic Supervision Details}{\getpagerefnumber {ref-12}}{\getrefbykeydefault {ref-12}{anchor}{}}%
\contentsline {section}{\numberline {\getrefnumber {ref-17}}Post-training Data and Semantic Resources}{\getpagerefnumber {ref-17}}{\getrefbykeydefault {ref-17}{anchor}{}}%
\contentsline {section}{\numberline {\getrefnumber {ref-24}}Models, Baselines, and Implementation}{\getpagerefnumber {ref-24}}{\getrefbykeydefault {ref-24}{anchor}{}}%
\contentsline {section}{\numberline {\getrefnumber {ref-32}}Evaluation Protocols and Metrics}{\getpagerefnumber {ref-32}}{\getrefbykeydefault {ref-32}{anchor}{}}%
\contentsline {subsection}{\numberline {\getrefnumber {ref-33}}Cell-type Annotation Transfer}{\getpagerefnumber {ref-33}}{\getrefbykeydefault {ref-33}{anchor}{}}%
\contentsline {subsection}{\numberline {\getrefnumber {ref-34}}Cancer-Finder}{\getpagerefnumber {ref-34}}{\getrefbykeydefault {ref-34}{anchor}{}}%
\contentsline {subsection}{\numberline {\getrefnumber {ref-35}}Drug Sensitivity}{\getpagerefnumber {ref-35}}{\getrefbykeydefault {ref-35}{anchor}{}}%
\contentsline {subsection}{\numberline {\getrefnumber {ref-36}}Gene-level Evaluation}{\getpagerefnumber {ref-36}}{\getrefbykeydefault {ref-36}{anchor}{}}%
\contentsline {subsection}{\numberline {\getrefnumber {ref-39}}Perturbation Prediction}{\getpagerefnumber {ref-39}}{\getrefbykeydefault {ref-39}{anchor}{}}%
\contentsline {subsection}{\numberline {\getrefnumber {ref-40}}Representation Analyses}{\getpagerefnumber {ref-40}}{\getrefbykeydefault {ref-40}{anchor}{}}%
\contentsline {subsection}{\numberline {\getrefnumber {ref-41}}Direct Cell-type Inference}{\getpagerefnumber {ref-41}}{\getrefbykeydefault {ref-41}{anchor}{}}%
\contentsline {subsection}{\numberline {\getrefnumber {ref-42}}Ablation and Data Scaling}{\getpagerefnumber {ref-42}}{\getrefbykeydefault {ref-42}{anchor}{}}%
\contentsline {section}{\numberline {\getrefnumber {ref-43}}Extended Results and Analyses}{\getpagerefnumber {ref-43}}{\getrefbykeydefault {ref-43}{anchor}{}}%
\contentsline {subsection}{\numberline {\getrefnumber {ref-44}}Extended Frozen Downstream Transfer}{\getpagerefnumber {ref-44}}{\getrefbykeydefault {ref-44}{anchor}{}}%
\contentsline {subsubsection}{\numberline {\getrefnumber {ref-47}}Cell-type Annotation Transfer}{\getpagerefnumber {ref-47}}{\getrefbykeydefault {ref-47}{anchor}{}}%
\contentsline {subsubsection}{\numberline {\getrefnumber {ref-56}}Cancer-Finder}{\getpagerefnumber {ref-56}}{\getrefbykeydefault {ref-56}{anchor}{}}%
\contentsline {subsubsection}{\numberline {\getrefnumber {ref-58}}Drug Sensitivity}{\getpagerefnumber {ref-58}}{\getrefbykeydefault {ref-58}{anchor}{}}%
\contentsline {subsubsection}{\numberline {\getrefnumber {ref-60}}Gene-level Evaluation}{\getpagerefnumber {ref-60}}{\getrefbykeydefault {ref-60}{anchor}{}}%
\contentsline {subsubsection}{\numberline {\getrefnumber {ref-66}}Perturbation Prediction}{\getpagerefnumber {ref-66}}{\getrefbykeydefault {ref-66}{anchor}{}}%
\contentsline {subsection}{\numberline {\getrefnumber {ref-68}}Representation Analyses}{\getpagerefnumber {ref-68}}{\getrefbykeydefault {ref-68}{anchor}{}}%
\contentsline {subsection}{\numberline {\getrefnumber {ref-71}}Direct Cell-type Inference Audits}{\getpagerefnumber {ref-71}}{\getrefbykeydefault {ref-71}{anchor}{}}%
\contentsline {subsection}{\numberline {\getrefnumber {ref-76}}Ablations, Scaling, and Sensitivity}{\getpagerefnumber {ref-76}}{\getrefbykeydefault {ref-76}{anchor}{}}%
\contentsline {section}{\numberline {\getrefnumber {ref-86}}Extended Case Studies and Diagnostics}{\getpagerefnumber {ref-86}}{\getrefbykeydefault {ref-86}{anchor}{}}%
\contentsline {subsection}{\numberline {\getrefnumber {ref-87}}Neocortex Regional-composition Case}{\getpagerefnumber {ref-87}}{\getrefbykeydefault {ref-87}{anchor}{}}%
\contentsline {subsection}{\numberline {\getrefnumber {ref-91}}Low-accuracy OOD Annotation Case}{\getpagerefnumber {ref-91}}{\getrefbykeydefault {ref-91}{anchor}{}}%
\begingroup
\contentsline {subsection}{\numberline {\getrefnumber {ref-93}}Continuous Differentiation Structure}{\getpagerefnumber {ref-93}}{\getrefbykeydefault {ref-93}{anchor}{}}%
\endgroup
\begingroup
\contentsline {subsection}{\numberline {\getrefnumber {ref-96}}Cross-platform Evaluation on Smart-Seq2}{\getpagerefnumber {ref-96}}{\getrefbykeydefault {ref-96}{anchor}{}}%
\endgroup

\endgroup
\clearpage

\section{Semantic Supervision Details}\label{ref-12}

\subsection{Ontology-aware cell supervision}\label{ref-13}
Cell identity uses the classification head and asymmetric ontology soft-label
loss defined in the main text. The OWL parser retains Cell Ontology classes and
\texttt{rdfs:subClassOf} links whose endpoints are Cell Ontology terms, with
edges directed from child to parent. Alternative CL identifiers, including
CL-valued database cross-references, are mapped to canonical CL terms;
redundant transitive edges are removed, and acyclicity is checked. Intermediate
ontology nodes remain in the graph even though the prediction head is
restricted to the observed output classes.

For each output class, shortest upward distances to all reachable ancestors
are computed by breadth-first traversal, including the class itself at distance
zero. The implementation then evaluates all shared ancestors, as required for
multiple inheritance. Missing output terms or class pairs without a shared
ancestor raise an error rather than receiving an imputed cost. The offline cost
and row-normalized soft-target matrices use the classifier class order: rows
index true classes and columns index candidate classes.

\begin{figure*}[htbp]
    \centering
    \includegraphics[width=0.98\textwidth]{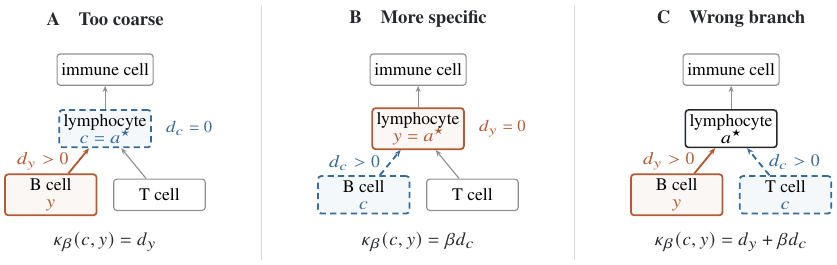}
    \caption{Three cases induced by the asymmetric ontology cost. Orange solid
    paths mark the reference-side distance
    $d_y=d_{\uparrow}(y,a^\star)$; blue dashed paths mark the candidate-side
    distance $d_c=d_{\uparrow}(c,a^\star)$. A coarse ancestor prediction pays
    $d_y$, a more-specific descendant prediction pays the discounted cost
    $\beta d_c$, and a sibling error pays both. For clarity, the schematic uses
    tree-shaped examples; the implemented loss minimizes over all shared
    ancestors in the Cell Ontology DAG.}
    \label{ref-14}
\end{figure*}

Figure~\ref{ref-14} summarizes the three canonical behaviors
induced by its asymmetric path cost. The construction follows the broader
hierarchy-aware principle that semantically related mistakes should receive
different costs, while adapting it to the Cell Ontology DAG and the asymmetric
specificity preference used by \spore~\citep{making_better_mistakes,hierarchical_ce,cellontology}.

Implementation checks verify exact, ancestor, descendant, sibling, and
multiple-inheritance cases, together with target normalization.

\subsection{Biological-context alignment}\label{ref-15}

Both context objectives use the normalized cell projection and frozen BioLORD
targets defined in the main text~\citep{biolord2022,biolord2023}. Cosine
regression aligns each cell only with its positive target. The primary
fixed-bank objective instead scores that target against one entry for every
unique canonical context represented in the post-training training split.
Repeated cells therefore do not duplicate candidates, and the candidate set is
independent of microbatch size and gradient accumulation. The bank is sorted by
stable context identifier and materialized as an L2-normalized matrix.
Appendix~\ref{ref-19} specifies the fine-tissue, broad-tissue, and
disease-or-state strings from which these targets are constructed.

\subsection{Gene-semantic alignment}\label{ref-16}

Gene semantics use one fixed, L2-normalized GenePT registry and a trainable
projector; sciLaMA provides a related precedent for introducing language-model
gene knowledge into single-cell representations~\citep{genePT,scilama}. The
registry is mapped to model-vocabulary rows before training. Uncovered rows
retain a false coverage mask and never contribute to the loss. At each
optimization step, the implementation samples covered model-level gene rows
uniformly without replacement, independently of the genes expressed by cells
in the current mini-batch. Thus the supervision unit is a vocabulary row, not
a cell or contextualized token occurrence. The reported configurations with 
active gene-semantic supervision sample up
to 8,192 covered rows per optimization step. GenePT targets remain fixed;
the projector is trainable, and the underlying model-level gene rows are
updated only when the backbone stage exposes them as trainable parameters.
Model-specific vocabulary mappings and trainable interfaces are reported in
Appendix~\ref{ref-27}.

\section{Post-training Data and Semantic Resources}\label{ref-17}

\subsection{CELLxGENE post-training corpus}\label{ref-18}

The shared asset is derived from the Homo sapiens measurement in CELLxGENE
Census LTS \texttt{2025-11-08}~\citep{cellxgene}. Candidate observations are
primary data and belong to one of seven 10x assay categories (3$'$ v1--v3,
5$'$ v1--v2, or the 3$'$/5$'$ transcription-profiling categories). Rows with
unknown donors or missing/unknown \texttt{cell\_type\_ontology\_term\_id} are
removed. Eligible labels have at least 5,000 cells and 30 donors in the
filtered Census. Within each eligible label, cells are ordered by a
deterministic BLAKE2b priority of seed 13 and \texttt{soma\_joinid}, and at
most 5,000 cells are retained. The capped candidates are then ordered globally
by the same priority, and the first 100,000 cells are selected. This produces
375 observed Cell Ontology labels and 20,469 gene features.

Complete donors are assigned to train, validation, or test with seed 13 and
nominal 70/15/15 proportions. The realized split contains 69,809/15,001/15,190
cells and 6,061/1,333/1,153 donors, respectively, with no donor overlap. All
375 output classes are represented in the training partition. Only the 69,809
training cells participate in post-training; the full 100,000-cell asset
supplies the shared donor-held-out cell-type protocol. The manifest's
\texttt{soma\_joinid}, ontology label, and split are preserved across
backbones. Model-native tokenization may remove unavailable genes but may not
resample cells or alter split membership.

\subsection{Context-target construction}\label{ref-19}

The context manifest maps CELLxGENE \texttt{tissue} to fine tissue,
\texttt{tissue\_general} to broad or organ-level anatomical context, and
\texttt{disease} to disease or physiological state. Values are stripped of
surrounding whitespace. The case-insensitive placeholders empty string,
\texttt{na}, \texttt{n/a}, \texttt{nan}, \texttt{none}, \texttt{not
applicable}, \texttt{not available}, \texttt{unknown}, and
\texttt{unspecified} are masked. Disease strings are split only on the literal
delimiter \texttt{ || }; terms are stripped, deduplicated, and sorted
case-insensitively. The explicit value \texttt{normal} is retained as a
biological state. No ontology-name substitution or synonym expansion is
applied.

\begingroup
\definecolor{promptbackground}{HTML}{F7F7F8}
\definecolor{promptrule}{HTML}{6B7280}
\definecolor{promptlabel}{HTML}{1F2937}
\newcommand{\promptpanel}[2]{%
  \par\smallskip\noindent
  \begingroup\setlength{\fboxsep}{0pt}%
  \vbox{%
    \offinterlineskip
    {\color{promptrule}\hrule height 0.6pt}%
    \hbox{\colorbox{promptbackground}{%
      \makebox[62pt][c]{\small\scshape\color{promptlabel}#1}%
      \begin{minipage}[c]{\dimexpr\linewidth-68pt\relax}
        \vspace{2.75pt}\raggedright\small\ttfamily\color{black}#2\par\vspace{2.75pt}
      \end{minipage}\hspace{6pt}}}%
    {\color{promptrule}\hrule height 0.6pt}}%
  \endgroup\par\smallskip}
For the experiments, the deduplicated joint records are serialized exactly as
\promptpanel{Template}{%
Cellular context: {\textbf{\{tissue\}}}, within the broader\\
anatomical context of {\textbf{\{tissue\_general\}}}; disease or\\
physiological state: {\textbf{\{terms\}}}.}
\noindent Multiple disease terms are joined by a semicolon followed by one space; an
absent disease list is rendered as \texttt{not specified}. The sentence builder requires nonempty
fine and broad tissue values; all 100,000 cells in the final asset satisfy this
requirement. For example:
\promptpanel{Example}{%
Cellular context: {\textbf{ascending aorta}}, within the broader\\
anatomical context of {\textbf{vasculature}}; disease or\\
physiological state: {\textbf{normal}}.}
\endgroup

Each normalized payload receives a deterministic stable identifier, yielding
712 unique joint contexts. Cells join targets explicitly through
\texttt{soma\_joinid} and this context identifier; JSON or H5AD row order is
never used as an implicit join. Dataset, donor,
cell identifier, and cell-type label remain available for audits but never
enter the semantic text.

\subsection{Context-target input-data audit}\label{ref-20}

All three context fields are populated in the final 100,000-cell asset. Their
distributions are nevertheless uneven: fine tissue is long-tailed, broad
tissue is concentrated, and disease/state is dominated by the explicit
``normal'' state. Table~\ref{ref-21} records the compact audit that
governed target construction.

\FloatBarrier

\begin{table}[htbp]
\caption{Metadata audit for the shared 100k donor-split CELLxGENE asset.
``Top-5'' is the fraction of cells covered by the five most frequent values.}
\label{ref-21}
\centering\small
\setlength{\tabcolsep}{3pt}
\begin{tabular}{@{}lrrrrr@{}}
\toprule
Field & Unique & Observed cells & Top value & Top-5 & \shortstack{Multi-label\\cells} \\
\midrule
Fine tissue & 362 & 100,000 & blood (31.41\%) & 50.01\% & 0 \\
Broad tissue & 65 & 100,000 & blood (31.43\%) & 76.86\% & 0 \\
Disease/state & 225 & 100,000 & normal (61.83\%) & 79.11\% & 3,621 (3.62\%) \\
\bottomrule
\end{tabular}
\end{table}

\begin{figure}[!htbp]
\centering
\includegraphics[width=\linewidth]{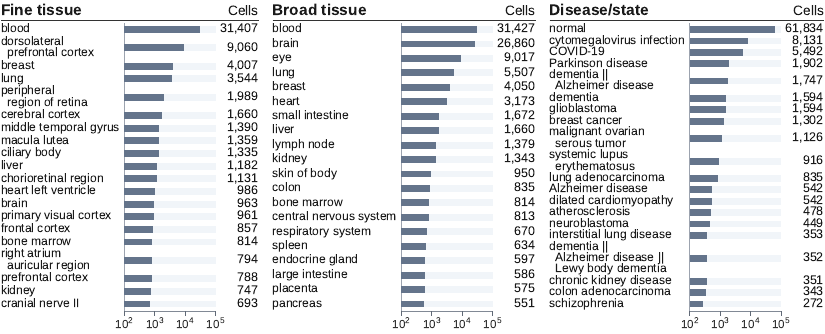}
\caption{Marginal distributions of the three context fields in the shared
100k donor-split CELLxGENE asset. The figure complements
Table~\ref{ref-21} by showing the long tail beyond its top-value
summaries: fine tissue has many
low-frequency values, broad tissue is more concentrated, and \texttt{normal}
is an explicit majority disease/state value rather than a missing-value code. Bars use a $\log_{10}$ scale.}
\label{ref-22}
\end{figure}

\FloatBarrier

The target-construction protocol retains \texttt{normal} as an explicit state
and preserves all normalized terms for multi-label disease/state entries.
Dataset and donor identifiers are excluded from semantic targets. Every
observed fine tissue maps to exactly one broad tissue value in this asset. The
machine-readable audit retains the complete value counts, split presence,
fine-to-broad pairs, and multi-label terms; none is treated as model
performance.

\subsection{External semantic resources and provenance}\label{ref-23}

\paragraph{Cell Ontology.}
We use the official versioned \texttt{cl-basic.owl} release of
\texttt{2026-06-08} for AOSL supervision~\citep{cellontology}. Ontologies used
only for evaluation are documented with the corresponding protocol in
Appendix~\ref{ref-40}, not as supervision resources here
\citep{scfmbench}.

\paragraph{BioLORD context targets.}
The 712 canonical strings defined in Appendix~\ref{ref-19} are
encoded offline with \texttt{FremyCompany/BioLORD-2023}, revision
\texttt{167aab527b238a50ca65\allowbreak 224e6319215d2ff4fc9f}, producing row-normalized
float32 vectors of dimension 768. BioLORD-2023 is the biomedical encoder used
for these context targets~\citep{biolord2022,biolord2023}.

\paragraph{GenePT targets.}
The fixed registry is derived from NCBI gene summaries embedded by
\texttt{text-embedding-ada-002}~\citep{genePT,scilama}. After trimming and
uppercasing symbols, removing duplicates, rejecting invalid or zero-norm
vectors, and L2 normalizing, the registry contains 93,428 unique symbols with
1,536-dimensional float32 targets. Model-specific mappings belong to
Appendix~\ref{ref-27}. Likewise, the fixed ESM-2
gene/protein inputs used by UCE and TF-Sapiens are model resources documented
there, not GenePT supervision targets~\citep{esm2}.

\section{Models, Baselines, and Implementation}\label{ref-24}

\subsection{Baselines}\label{ref-25}

We evaluate \spore against representative single-cell foundation models and
non-foundation baselines. Table~\ref{ref-26} summarizes the
architectural characteristics and roles of all evaluated models.

\paragraph{Single-cell foundation models.}

\textbf{Geneformer} is a rank-based scFM pretrained with masked gene
modeling, serving as a representative self-supervised RNA foundation model
\citep{geneformer}.
\textbf{scGPT} represents expression-token models that incorporate
expression values through value binning and supports multiple single-cell
modalities~\citep{scgpt}.
\textbf{scFoundation} uses continuous value projection and a
large-scale RNA pretraining corpus, providing another representative
expression-based foundation model~\citep{scfoundation}.

\textbf{scCello} and \textbf{TEDDY-G} represent supervised or
knowledge-guided scFMs, where cell-type labels, ontology information, or
metadata supervision are incorporated during model construction
\citep{sccello,teddy}.
They provide comparisons with models that already exploit biological
annotations.

\textbf{UCE} and \textbf{TF-Sapiens} are included as gene-prior-aware models
that leverage protein-language-model-derived information for gene
representation~\citep{uce,transcriptformer}.
They provide complementary pretrained interfaces in which protein- or
evolution-derived gene priors are incorporated during model construction.

\paragraph{Supervised and conventional baselines.}

\textbf{CellTypist}  provides a regularized linear cell-annotation reference~\citep{celltypist}. \textbf{scTab} provides atlas-scale supervised classifiers, while \textbf{HCE-scTab} further incorporates Cell Ontology structure
through hierarchical cross-entropy and provides an ontology-aware supervised
annotation reference~\citep{sctab,hierarchical_ce}.

We further include conventional representation-learning baselines
(HVG/PCA, scVI, Harmony) and expression-based or task-specific predictors as
non-foundation references where their evaluation interfaces are well defined
\citep{scvi,harmony}.

\begin{table}[t]
\caption{Summary of evaluated single-cell models and non-foundation baselines.}
\label{ref-26}
\centering
\footnotesize
\setlength{\tabcolsep}{1.5pt}
\begin{tabular}{lrrrrrr}
\toprule
Model & Params$^\dagger$ & \shortstack{Pretraining\\scale} & \shortstack{Input\\genes} & \shortstack{Output\\dim} & \shortstack{Gene interface /\\prior} & Supervised \\
\midrule
\multicolumn{7}{l}{\textit{Expression-pretrained foundation models}} \\
\midrule
Geneformer-6L & 10M & 30M cells & 2,048 ranked genes & 256 & Lookup & $\times$ \\
scGPT & 53M & 33M cells & 1,200 HVGs & 512 & Lookup & $\times$ \\
scFoundation & 100M & 50M cells & 19,264 genes & 3,072 & Value projection & $\times$ \\
\midrule
\multicolumn{7}{l}{\textit{Supervised or ontology-aware foundation models}} \\
\midrule
scCello & 10M & 22M cells & 2,048 ranked genes & 200 & Lookup & $\checkmark$ \\
TEDDY-G 70M & 71M & 116M cells & 2,048 ranked genes & 512 & Lookup & $\checkmark$ \\
\midrule
\multicolumn{7}{l}{\textit{Gene/protein-prior foundation models}} \\
\midrule
UCE & 650M & 36M cells & 1,024 sampled genes & 1,280 & ESM-2 15B & $\times$ \\
TF-Sapiens & 368M & 57M cells & 2,047 genes with counts & 2,048 & ESM-2 3B & $\times$ \\
\midrule
\multicolumn{7}{l}{\textit{Supervised classifier baseline}} \\
\midrule
scTab & 10M & 22M cells & 19,331 protein-coding genes & -- & -- & $\checkmark$ \\
\midrule
\multicolumn{7}{l}{\textit{Conventional baselines}} \\
\midrule
HVG/PCA & -- & -- & HVGs & -- & -- & $\times$ \\
scVI & -- & -- & All genes & -- & -- & $\times$ \\
Harmony & -- & -- & PCA & -- & -- & $\times$ \\
Expression MLP & -- & -- & All genes & -- & -- & $\checkmark$ \\
\bottomrule
\end{tabular}

\vspace{2pt}
\footnotesize
$^\dagger$ Parameter counts denote trainable parameters of the evaluated
model and exclude frozen external encoders where applicable.
\end{table}

\subsection{Backbone-specific \spore integration}\label{ref-27}

\paragraph{Backbone selection and scope.}
The post-training backbone sweep was designed to cover distinct pretraining
designs. Geneformer represents generic self-supervised pretraining; scCello and TEDDY-G represent
models incorporating explicit biological annotations or ontology structure
during pretraining; and UCE and TF-Sapiens represent protein-informed
architectures using ESM-derived gene representations. scGPT and scFoundation
are included as additional frozen scFM references but are not part of the
paired post-training sweep.

\paragraph{Geneformer, scCello, and TEDDY-G.}
All three backbones use the full set of semantic supervision branches and
expose trainable model-level gene-embedding tables for GenePT alignment.
Covered or sampled embedding rows are projected to the GenePT space through a
trainable projector and aligned to fixed GenePT targets. These gene embeddings
are updated together with the declared backbone parameters and semantic heads
during Stage~2. For scCello and TEDDY-G, the gene branch operates directly on
the input gene-embedding table rather than the native prediction or decoder
head. Geneformer retains its native rank-tokenization and representation
interface; all Geneformer results reported in this paper use the V1-10M
6-layer backbone with a 256-dimensional hidden representation. 
TEDDY-G refers to the TEDDY-G 70M variant throughout our experiments.

\paragraph{UCE and TF-Sapiens.}
Both backbones retain their native ESM-derived gene interfaces during
\spore{} post-training. Because these interfaces are fixed rather than
trainable model-level gene vocabularies, the GenePT branch is not activated
($\lambda_{\mathrm{gene}}=0$); \spore{} therefore applies ontology-aware cell
supervision and biological-context supervision only. Their native gene
interfaces remain unchanged for gene-level evaluation.

Each backbone otherwise retains its model-specific preprocessing and
representation interface.

\subsection{Stage-wise optimization details}
\label{ref-28}

Stage~1 trains the semantic interfaces with the backbone frozen. Stage~2 is
initialized from the selected Stage~1 checkpoint and jointly optimizes the
declared backbone parameters and semantic interfaces with separate learning
rates.

Stage~2 adaptation is backbone-specific. Geneformer, scCello, and TEDDY-G use
full-backbone adaptation. UCE updates only its top eight transformer layers
while keeping the native gene-embedding table frozen, whereas TF-Sapiens
updates the full backbone at the backbone learning rate while keeping its
native gene-embedding table frozen.

For configurations with gene-semantic supervision, the first 5\% of Stage~2
serves as a projector warm-up period, during which the backbone remains frozen.
The GenePT loss weight is linearly ramped from zero to its maximum value over
the first 10\% of optimization steps. All reported configurations use AdamW
with constant learning rates and no learning-rate scheduler.

\subsection{Checkpoint selection and reuse}
\label{ref-29}

Checkpoint selection uses only the post-training validation split, with
hMacro-F1 as the selection metric; downstream test performance is not used for
checkpoint selection. One selected checkpoint is retained for each
post-trained backbone and reused across all applicable downstream tasks without
task-specific backbone selection or adaptation.

\subsection{Hyperparameters}
\label{ref-30}

\begin{table}[h]
\caption{Core post-training hyperparameters for the primary configurations
reported in the paper. Microbatch is the number of cells per forward pass;
effective batch is microbatch multiplied by gradient accumulation. N/A denotes
an inactive objective or an inapplicable parameter.}
\label{ref-31}
\centering
\small
\setlength{\tabcolsep}{1.8pt}
\begin{tabular}{@{}lccc rrrrrrrrr@{}}
\toprule
Backbone
& \shortstack{Cell\\(AOSL)}
& Context
& Gene
& \shortstack{Micro\\batch}
& Accum.
& \shortstack{Eff.\\batch}
& Epochs
& \shortstack{Head\\LR}
& \shortstack{Backbone\\LR}
& WD
& $\lambda_{\rm ctx}$
& $\lambda_{\rm gene}$ \\
\midrule

Geneformer
& $\checkmark$ & $\checkmark$ & $\checkmark$
& 32 & 1 & 32 & 3
& $10^{-3}$ & $2\times10^{-5}$ & 0.01
& 0.1 & 0.05 \\

scCello
& $\checkmark$ & $\checkmark$ & $\checkmark$
& 2 & 1 & 2 & 3
& $10^{-4}$ & $10^{-6}$ & 0.01
& 0.1 & 0.05 \\

TEDDY-G 70M
& $\checkmark$ & $\checkmark$ & $\checkmark$
& 2 & 1 & 2 & 3
& $10^{-5}$ & $10^{-5}$ & 0.01
& 0.1 & 0.05 \\

UCE
& $\checkmark$ & $\checkmark$ &
& 1 & 16 & 16 & 3
& $10^{-4}$ & $10^{-6}$ & $10^{-4}$
& 0.1 & N/A \\

TF-Sapiens
& $\checkmark$ & $\checkmark$ &
& 2 & 8 & 16 & 3
& $10^{-4}$ & $10^{-6}$ & $10^{-4}$
& 0.1 & N/A \\

\bottomrule
\end{tabular}
\end{table}

For all configurations, $\lambda_{\rm cell}=1$. For gene-semantic
configurations, the value of $\lambda_{\rm gene}$ shown in the table is its
maximum value after the linear ramp described above.

Unless otherwise specified, the AOSL soft-target construction uses
$\beta_{\rm AOSL}=0.5$ and $\tau_{\rm AOSL}=0.5$. UCE and TF-Sapiens use
$\beta_{\rm AOSL}=0.5$ and $\tau_{\rm AOSL}=1.0$.

Across all backbones, the context projector is a two-layer MLP with hidden
width 512 and output dimension 768, followed by L2 normalization to match the
BioLORD-2023 target space. Geneformer, scCello, TEDDY-G, and TF-Sapiens use
the contrastive context objective with temperature 0.07 and
$\lambda_{\rm ctx}=0.1$. UCE instead uses cosine context regression with
$\lambda_{\rm ctx}=0.1$, for which the temperature parameter is not used.

The three full three-branch configurations---Geneformer, scCello, and
TEDDY-G---use a GenePT row sample size of $M=8192$ and a $10\times$ GenePT
projector learning-rate multiplier.

\FloatBarrier
\section{Evaluation Protocols and Metrics}\label{ref-32}
Unless otherwise noted, paired frozen and post-trained models use the same
downstream data, splits, readouts, and evaluation metrics. Model-specific
preprocessing or gene mapping follows each backbone's native input interface
without changing the evaluation target. Where the executed protocol differs
from a referenced benchmark, we describe the executed setting below.

\subsection{Cell-type Annotation Transfer}\label{ref-33}
\paragraph{Data and split.} We evaluate cell-type transfer on the fixed
100,000-cell human subset constructed from CELLxGENE Census LTS
\texttt{2025-11-08}~\citep{cellxgene}; Appendix~\ref{ref-18}
describes its construction. The task uses a 375-class
\texttt{cell\_type\_ontology\_term\_id} label universe and one shared
donor-disjoint train/validation/test manifest. Each model applies its native
input preprocessing to the same cells, labels, and split assignments.

\paragraph{Readout.}
Cell-type evaluation uses the shared donor-held-out split and the same
375-class label universe for all models. Backbones are frozen and the 
same MLP readout, with hidden dimensions \(512\) and \(375\), ReLU activation,
and dropout \(0.1\), is fitted on the training partition, selected on validation data, and evaluated on held-out donors. 
The readout is trained with AdamW for at most 20 epochs, with validation-based checkpoint selection. Post-training optimization and checkpoint selection are
described in Appendices~\ref{ref-28}
and~\ref{ref-29}.

\paragraph{Metrics.} We report hierarchy-compatible accuracy (hAcc) and
class-unweighted macro-F1 (hMacro-F1). Let $c_i=1$ when the prediction
$\hat y_i$ matches the reference $y_i$ or is an \texttt{is\_a} descendant of
$y_i$ in Cell Ontology, and $c_i=0$ otherwise. Then
\begin{equation}
    \mathrm{hAcc}=\frac{1}{n}\sum_{i=1}^{n}c_i.
\end{equation}
hMacro-F1 is computed over the 375 classes after compatible descendant
predictions are assigned to their reference labels. The additional ontology
metrics for direct semantic inference are defined in
Appendix~\ref{ref-41}.

\subsection{Cancer-Finder}\label{ref-34}

\paragraph{Data, split, and metric.}
We follow the Cancer-Finder transfer setting on TISCH
\citep{tisch,scfmbench}. The downstream task predicts malignant versus
non-malignant cell identity and evaluates four held-out tissue domains:
Blood, Bone, Brain, and Eye. For each domain, the classifier is fitted using
the registered training domains and evaluated on the held-out domain.
Performance is reported as the unweighted mean AUROC across the four domains,
with per-domain results reported in Table~\ref{ref-57}.

\paragraph{Readout and model selection.}
Each backbone provides its frozen cell representation after model-native
preprocessing. We use the SequencingCancerFinder predictor trained with the
VREx objective~\citep{cancerfinder,rex}, applied consistently to the frozen
and post-trained representations. Downstream training and model selection
follow the fixed Cancer-Finder/scFM-Bench evaluation configuration used in
our implementation~\citep{scfmbench}.

\subsection{Drug Sensitivity}\label{ref-35}

\paragraph{Data, split, and metric.}
We follow the SCAD drug-response transfer setting~\citep{scad} for
Sorafenib, NVP-TAE684, PLX4720\_451Lu, and Etoposide. For each compound,
all methods use the same registered stratified five-fold split over cell
lines. Performance is measured by held-out ROC-AUC for each drug, and the
primary score is the unweighted mean across the four drugs. Per-drug results
are reported in Table~\ref{ref-59}.

\paragraph{Readout and model selection.}
Frozen cell representations are supplied to the SCAD downstream pipeline, with the backbone fixed throughout downstream fitting. We use the released SCAD feature extractor, predictor, and adversarial discriminator~\citep{scad,scfmbench}. To preserve comparability with the released benchmark, downstream model selection follows the SCAD/scFM-Bench evaluation protocol.

\subsection{Gene-level Evaluation}\label{ref-36}

These evaluations operate on frozen model-level gene representations rather
than cell embeddings. Tissue specificity evaluates single-gene tissue prediction,
whereas UGRN evaluates pairwise regulatory-link transfer. For UCE and
TF-Sapiens, both tasks use the native fixed ESM-derived gene vectors; these
interfaces are unchanged between the frozen and \spore{} PT checkpoints and
are not affected by GenePT alignment.

\subsubsection{Tissue Specificity Transfer}\label{ref-37}

\paragraph{Data, split, and metric.}
Gene--Tissue uses the FRoGS tissue-specific gene labels
\citep{frogs,scfmbench}, excluding genes assigned to multiple tissue labels.
Gene identifiers are mapped to each model's validated gene-vector vocabulary,
and genes without a corresponding vector are excluded. We use five fixed
80/20 train/test gene splits with seeds 0--4. Performance is reported as
accuracy averaged over the five splits, with macro-F1 as a secondary metric.
The evaluated vocabulary contains 291--298 genes depending on the model;
coverage is reported with the results.

\paragraph{Readout.}
For each split, a random forest with 100 trees and maximum depth 5 is fitted
to the frozen training-gene vectors and evaluated on the held-out genes. The
same readout protocol is used for all representations.

\subsubsection{Gene Regulatory Network Inference}\label{ref-38}

\paragraph{Data, split, and metric.}
UGRN evaluates TF--target links across the registered STRING, NonSpecific,
LOFGOF, and Specific network settings~\citep{universal_grn}. The
Baseline-Emb protocol trains on STRING:hESC and evaluates the registered
non-hESC network--data endpoints. Gene identifiers are mapped to each
model's validated gene-vector vocabulary before constructing edge features.
Performance is measured by AUPRC for each held-out endpoint, and the primary
score is the unweighted mean across endpoints. Endpoint-level results are
reported in Table~\ref{ref-64}.

\paragraph{Readout.}
Baseline-Emb represents each candidate edge using the sum of the frozen
TF and target gene vectors and fits the same transfer MLP,
\(d\rightarrow128\rightarrow64\rightarrow1\), with ReLU hidden activations
and a sigmoid output, on the STRING:hESC training edges for every backbone.
The classifier and negative-sampling
protocol are held fixed across representations.

\paragraph{Label-availability diagnostic.}
For the Geneformer diagnostic, we additionally vary the fraction of
STRING:hESC training edges over $1$, $5$, $10$, $25$, and $100\%$ while
keeping the representations, held-out endpoints, and edge-classifier protocol
fixed. All points are evaluated on the same coverage-matched set of 18
non-hESC endpoints (150{,}207 evaluation edges).

\subsection{Perturbation Prediction}\label{ref-39}

\paragraph{Data and metric.}
We evaluate the Norman\_1 panel of PertEval-scFM
\citep{perteval,genetic_interactions} using the shared precomputed SPECTRA
train/test artifacts. The SPECTRA sparsification levels are
$s\in\{0.0,0.1,\ldots,0.7\}$, with larger $s$ corresponding to increasingly
disconnected train/test perturbation relationships. Prediction error is
measured by test MSE at each split. We summarize performance by trapezoidal
integration of MSE over $s=0.0$--$0.7$ (AUSPC); lower values indicate lower
error across the shift range. $\Delta$AUSPC is the difference between the
parameter-free mean baseline and the method AUSPC, so positive values indicate
improvement. Table~\ref{ref-67} displays the $s=0.1$--$0.7$ split results; the
$s=0$ endpoint is included in the AUSPC calculation.

\paragraph{Readout.}
Frozen and post-trained representations are evaluated with the PertEval-scFM Norman MLP readout using the same SPECTRA sparsification splits and a fixed downstream configuration across all paired comparisons~\citep{perteval}. For each backbone, the post-trained row uses the selected
global checkpoint reported in Table~\ref{ref-6}, with the
backbone fixed during downstream fitting.

\subsection{Representation Analyses}\label{ref-40}

\paragraph{Cancer label efficiency.}
The Geneformer backbone remains frozen while a linear Cancer-Finder readout is
trained using $1$, $5$, $10$, $25$, or $100\%$ of the available downstream
training labels. Each fraction is evaluated on the same four held-out domains,
and AUROC is macro-averaged across domains. The $100\%$ point uses all
available training labels under this linear-probe protocol and is therefore
distinct from the task-specific Cancer-Finder result in
Table~\ref{ref-6}.

\paragraph{Ontology geometry.}
Within each of 39 tissue strata, we correlate mean cross-dataset cosine
similarity for each cell-type pair with the negative Cell Ontology shortest-path
distance using Spearman $\rho$, and macro-average the resulting correlations
across tissues. Frozen and post-trained representations use the same extraction
interface.

\paragraph{Biology-versus-assay accessibility.}
Cells are exactly matched by Cell Ontology label, tissue, and disease/state
before probe fitting. Dataset-disjoint five-fold probes separately predict the
biological target and the assay/platform target. Performance is reported as
chance-adjusted balanced accuracy,
$(\mathrm{BA}-1/K)/(1-1/K)$ for an endpoint with $K$ classes, averaged over
the five held-out-dataset folds. Biology and assay are treated as separate
endpoints, with frozen--post-training differences computed within each
endpoint. This analysis is a matched shortcut-control diagnostic and does not
establish causal removal of technical variation.

\subsection{Direct Cell-type Inference}\label{ref-41}

\paragraph{ID evaluation.}
The donor-held-out ID evaluation uses a fixed 164-class candidate bank and
10,494 matched cells from the shared CELLxGENE split.

\paragraph{OOD cohort construction.}
The OOD cohort is constructed from human primary-cell studies published after
2023, providing a temporal screen that places the cohort after the original
pretraining or release window of several earlier backbones. Candidate studies
are additionally excluded if their dataset ID, collection ID, or normalized
DOI overlaps the frozen post-training train/validation inventory. Cells are
retained only when their reference label maps to the fixed 164-class candidate
bank. Each retained study contains at least five comparable labels and three
donors. We then apply deterministic sampling caps of 100 cells per
study--donor--label group, 150 cells per study--label group, and 1,000 cells
per study. The resulting manifest contains 10,500 cells from 11 studies,
14 datasets, 302 donors, and 56 observed reference labels.

\paragraph{Inference protocol and metrics.}
The cell-identity head from the selected global checkpoint is applied directly,
without fitting a target-study classifier or updating the backbone. CellTypist,
scTab, and HCE-scTab are included as supervised annotation baselines
\citep{celltypist,sctab,hierarchical_ce}. The main comparison reports hAcc,
hMacro-F1, hierarchical F1 (hF), and LCAE. hAcc treats an exact prediction or
a valid \texttt{is\_a} descendant of the reference as correct; hMacro-F1 uses
the same hierarchy-compatible relation before class-unweighted averaging.
ID hMacro-F1 uses the fixed 164-class universe, whereas OOD hMacro-F1 is
averaged over the 56 reference classes observed in the OOD cohort.

For hF, let $A(y)$ denote the full Cell Ontology \texttt{is\_a} ancestor
closure of class $y$, including $y$ itself. Following
\citet{kiritchenkoHier2006,
sillaSurveyHierarchicalClassification2011}, we compute
\[
hP=
\frac{\sum_i |A(\hat y_i)\cap A(y_i)|}
     {\sum_i |A(\hat y_i)|},
\qquad
hR=
\frac{\sum_i |A(\hat y_i)\cap A(y_i)|}
     {\sum_i |A(y_i)|},
\qquad
hF=\frac{2hPhR}{hP+hR}.
\]

For the strict-error set
$\mathcal E=\{i:\hat y_i\neq y_i\}$, let
$d_{\downarrow}(a,y)$ denote the minimum directed hop count from ancestor
$a$ to descendant $y$. We define the symmetric LCA path distance as
\begin{equation}
d_i^{\mathrm{LCA}}
=
\min_{a\in A(y_i)\cap A(\hat y_i)}
\left[
d_{\downarrow}(a,y_i)+d_{\downarrow}(a,\hat y_i)
\right],
\qquad
\mathrm{LCAE}
=
\frac{1}{|\mathcal E|}
\sum_{i\in\mathcal E} d_i^{\mathrm{LCA}} .
\end{equation}
The minimum over shared ancestors accommodates multiple inheritance in the
ontology DAG. Setting $d_i^{\mathrm{LCA}}=0$ for exact matches gives
\begin{equation}
\mathrm{LCAA}
=
\frac{1}{n}\sum_{i=1}^{n}d_i^{\mathrm{LCA}}
=
\frac{|\mathcal E|}{n}\,\mathrm{LCAE}.
\end{equation}

The extended metric audit additionally reports reference specificity loss
(RSL),
\begin{equation}
d_i^{\mathrm{RSL}}
=
\min_{a\in A(y_i)\cap A(\hat y_i)}
d_{\downarrow}(a,y_i),
\qquad
\mathrm{RSL}
=
\frac{1}{|\mathcal E|}
\sum_{i\in\mathcal E}d_i^{\mathrm{RSL}} .
\end{equation}
RSL is asymmetric: a strict-error prediction that is a proper descendant of
the reference has zero reference-side distance, whereas LCAE also counts the
prediction-side displacement. The OOD cohort is not used for model fitting,
threshold selection, or checkpoint selection.

\subsection{Ablation and Data Scaling}\label{ref-42}

\paragraph{Component ablations.}
Using Geneformer as the anchor backbone, we compare Frozen, Cell (flat),
Cell (ontology), Context, Gene semantic, and the joint \spore{}
configuration. Cell (flat) uses ordinary cell-type supervision, Cell
(ontology) uses ontology-aware cell supervision, Context isolates
biological-context supervision, and Gene semantic trains only the
gene-semantic projector. All configurations are evaluated using the same
downstream task protocols as the primary frozen-transfer experiments.

\paragraph{Fixed-budget data scaling.}
We construct nested, cell-type-stratified subsets containing $1$, $3$, $10$,
$30$, and $100\%$ of the 69,809-cell post-training pool while keeping the
validation and test partitions fixed. All 375 training labels are represented
at every scale. Each subset is trained under the same 2,000-step optimizer
budget, and the reported checkpoint is selected on the fixed validation split.
The $0\%$ row denotes the frozen pretrained model and lies outside this
post-training grid. The $100\%$ scaling run is therefore distinct from the
three-epoch checkpoint used in Tables~\ref{ref-6}
and~\ref{ref-11}.

\section{Extended Results and Analyses}\label{ref-43}

\subsection{Extended Frozen Downstream Transfer}\label{ref-44}

\paragraph{Non-foundation decomposition.} Table~\ref{ref-45} resolves the
task-specific constituents of the composite non-foundation reference used in
the main downstream-transfer comparison.
\begin{table}[!htbp]

\caption{\textbf{Conventional and task-specific baseline references.}
The upper block decomposes the simple non-FM baseline in
Table~\ref{ref-6}; the lower block reports additional
task-specific references where applicable.}

\label{ref-45}

\centering\small
\begin{tabular}{@{}llccccc@{}}

\toprule
Representation & Task role
& Cell type
& Cancer
& Drug sens.
& Tissue spec.
& Perturb. \\
\midrule

\multicolumn{7}{@{}l}{\textit{Simple non-FM baseline components}} \\[1pt]

Expression / Raw-X
& cell/cancer/drug
& 0.778
& 0.735
& 0.631
& \na{}
& \na{} \\

One-hot
& gene
& \na{}
& \na{}
& \na{}
& 0.353
& \na{} \\

PertEval non-FM
& perturb.
& \na{}
& \na{}
& \na{}
& \na{}
& 0.0923 \\

\midrule

\multicolumn{7}{@{}l}{\textit{Additional task-specific references}} \\[1pt]

scVI normalized
& Cancer
& \na{}
& 0.765
& \na{}
& \na{}
& \na{} \\

FRoGS-ArchS4
& gene
& \na{}
& \na{}
& \na{}
& 0.859
& \na{} \\

FRoGS-GO
& gene
& \na{}
& \na{}
& \na{}
& 0.458
& \na{} \\

\bottomrule

\end{tabular}
\end{table}
\label{ref-46}
\FloatBarrier

\subsubsection{Cell-type Annotation Transfer}\label{ref-47}
\begin{table}[!htbp]
{
\caption{Cell-type transfer under hierarchy-compatible and exact-match evaluation. hAcc and hMacro-F1 accept exact or valid descendant predictions. Acc. and Macro-F1 require exact label matches. Both Macro-F1 and hMacro-F1 are averaged over the fixed 375-class label universe.}
\label{ref-48}}
\centering
\setlength{\tabcolsep}{4pt}
\begin{tabular}{@{}llrrrr@{}}
\toprule
\textbf{Method} & \textbf{Setting} & \textbf{hAcc} & \textbf{hMacro-F1} & \textbf{Acc.} & \textbf{Macro-F1} \\
\midrule
\textbf{Non-FM baseline} & task-specific & 0.778 & 0.507 & 0.724 & 0.450 \\
\midrule
\textbf{scGPT} & frozen & 0.772 & 0.371 & 0.683 & 0.289 \\
\textbf{scFoundation} & frozen & 0.654 & 0.270 & 0.530 & 0.194 \\
\midrule
\textbf{Geneformer} & frozen & 0.649 & 0.246 & 0.546 & 0.167 \\
 & \spore{} PT & 0.822 & 0.465 & 0.647 & 0.323 \\
\textbf{scCello} & frozen & 0.747 & 0.347 & 0.683 & 0.269 \\
 & \spore{} PT & 0.833 & 0.432 & 0.729 & 0.321 \\
\textbf{TEDDY-G 70M} & frozen & 0.665 & 0.334 & 0.572 & 0.262 \\
 & \spore{} PT & 0.824 & 0.520 & 0.674 & 0.404 \\
\textbf{UCE} & frozen & 0.839 & 0.524 & 0.781 & 0.462 \\
 & \spore{} PT & 0.874 & 0.605 & 0.845 & 0.564 \\
\textbf{TF-Sapiens} & frozen & 0.871 & 0.619 & 0.841 & 0.579 \\
 & \spore{} PT & 0.894 & 0.610 & 0.802 & 0.492 \\
\bottomrule
\end{tabular}
\end{table}

\FloatBarrier
\begingroup

\paragraph{Independent study-held-out frozen-feature transfer.}
\label{ref-49}
We compare frozen original and \spore{} Geneformer representations on
11 evaluation studies disjoint from global post-training train/validation
by cell, dataset, collection, and DOI. Each fold holds out one test study,
uses one validation study selected by fixed hash ordering, and trains on
the remaining nine. Evaluation includes query labels represented in the
training studies, covering 6,671 cells across ten evaluable studies.

Both models use matched 256-dimensional final-layer first-token features
and identical MLP readouts (512 hidden units, ReLU, dropout 0.1), trained
with flat cross-entropy and AdamW (learning rate $10^{-3}$, weight decay
$10^{-4}$, batch size 2,048) for 20 epochs.
To provide a matched fixed-horizon comparison, both representations use
the final checkpoint after the same 20-epoch readout budget across all
folds and seeds. Metrics are averaged equally
across the ten test studies; both macro-F1 metrics use each study's
training-supported reference classes.

\begin{table}[!htbp]

\centering
\caption{\textbf{Study-disjoint frozen-feature transfer with Geneformer.}
Each seed's scores
are equal-weight means over ten studies; summary rows report mean $\pm$
sample SD across three readout seeds. $\Delta = \spore - \mathrm{Frozen}$;
its summary is computed from paired seed-level differences.
Accuracy and Macro-F1 require exact label matches.}
\label{ref-50}
\begin{tabular}{llrrr}
\toprule
Metric & Readout seed & Frozen & \spore & $\Delta$ \\
\midrule
Accuracy & 13 & 0.4946 & 0.5656 & $+0.0709$ \\
 & 37 & 0.4902 & 0.5772 & $+0.0870$ \\
 & 42 & 0.4954 & 0.5683 & $+0.0729$ \\
 & Mean $\pm$ SD & $0.4934 \pm 0.0028$ & $0.5704 \pm 0.0061$ & $+0.0769 \pm 0.0088$ \\
\midrule
Macro-F1 & 13 & 0.4699 & 0.5564 & $+0.0865$ \\
 & 37 & 0.4640 & 0.5690 & $+0.1051$ \\
 & 42 & 0.4686 & 0.5645 & $+0.0959$ \\
 & Mean $\pm$ SD & $0.4675 \pm 0.0031$ & $0.5633 \pm 0.0064$ & $+0.0958 \pm 0.0093$ \\
\midrule
hAcc & 13 & 0.6129 & 0.7185 & $+0.1055$ \\
 & 37 & 0.6102 & 0.7230 & $+0.1128$ \\
 & 42 & 0.6127 & 0.7269 & $+0.1142$ \\
 & Mean $\pm$ SD & $0.6119 \pm 0.0015$ & $0.7228 \pm 0.0042$ & $+0.1109 \pm 0.0047$ \\
\midrule
hMacro-F1 & 13 & 0.5963 & 0.7081 & $+0.1118$ \\
 & 37 & 0.5930 & 0.7170 & $+0.1240$ \\
 & 42 & 0.5954 & 0.7188 & $+0.1234$ \\
 & Mean $\pm$ SD & $0.5949 \pm 0.0017$ & $0.7147 \pm 0.0057$ & $+0.1197 \pm 0.0069$ \\
\bottomrule
\end{tabular}
\end{table}

\FloatBarrier
\endgroup

\begingroup

\paragraph{Types absent from global post-training labels.}
\label{ref-51}

We evaluate a fixed Brodmann area 10 (BA10) cohort from the developing
human neocortex atlas~\citep{neocortex}: 15,171 cells from six donors and
seven canonical Cell Ontology classes absent from the 375 direct global
post-training labels. The cohort is study-disjoint from global
post-training train/validation data, verified by cell, dataset, collection,
and DOI identifiers. We compare the original Geneformer V1-10M Frozen
checkpoint with the same globally post-trained \spore{} checkpoint used
in the main experiments, using matched 256-dimensional final-layer
first-ranked-gene-token representations.

\subparagraph{Supervised donor-held-out classification.}
Each donor serves as the test set in turn, with one validation
donor selected by fixed hash ordering and the remaining four
used for training. All training splits contain seven classes.
Identical 256--512--7 ReLU MLPs (dropout 0.1) are trained
with cross-entropy and AdamW for 20 epochs, selecting the
first epoch with the highest validation macro-F1.
For each readout seed (13, 37, 42), we compute standard
macro-F1 from pooled held-out predictions across all donors
and report the mean and sample SD across seeds.

\begin{table}[!htbp]

\centering
\caption{\textbf{Geneformer frozen-feature transfer to BA10 types absent
from direct post-training labels.} Pooled held-out scores, mean $\pm$
sample SD across three readout seeds.}
\label{ref-52}
\begin{tabular}{lrr}
\toprule
Metric & Frozen & \spore{} \\
\midrule
Standard macro-F1 & $0.603169\pm0.001423$ & $0.708279\pm0.003415$ \\
Accuracy & $0.628853\pm0.003978$ & $0.760266\pm0.005025$ \\
\bottomrule
\end{tabular}
\end{table}

\spore{} improves pooled macro-F1 (Table~\ref{ref-52})
and all 18 donor--seed comparisons (Figure~\ref{ref-53}).

\begin{figure}[!htbp]

\centering
\includegraphics[width=\textwidth]{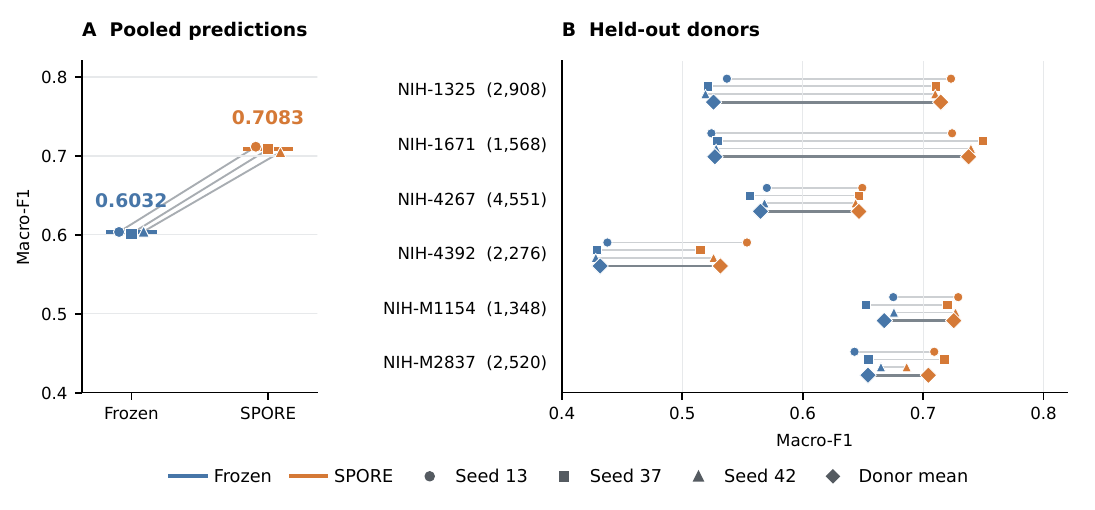}
\caption{\textbf{Geneformer frozen-feature transfer to BA10 unseen labels.}
(A) Macro-F1 from pooled held-out predictions for each readout seed;
horizontal marks show three-seed means. (B) All six held-out donors,
with cell counts in parentheses. Small markers show seeds 13/37/42;
diamonds show their means. Lines connect paired Frozen and \spore{} scores.
Both panels use the same seven labels absent from direct global
post-training supervision.}
\label{ref-53}
\end{figure}

\subparagraph{Cross-donor embedding retrieval.}
Using the same frozen representations, each cell retrieves
from the other five donors by L2-normalized cosine similarity.
Labels are used only to evaluate same-class retrieval, without
target-label fitting. We compute full-ranking average precision
per query and average within classes, then equally across seven
classes (class-macro mAP). Precision@10 and Precision@50
use the same weighting. All 15,171 queries are evaluable.

\begin{figure}[!htbp]
\centering

\includegraphics[width=\textwidth]{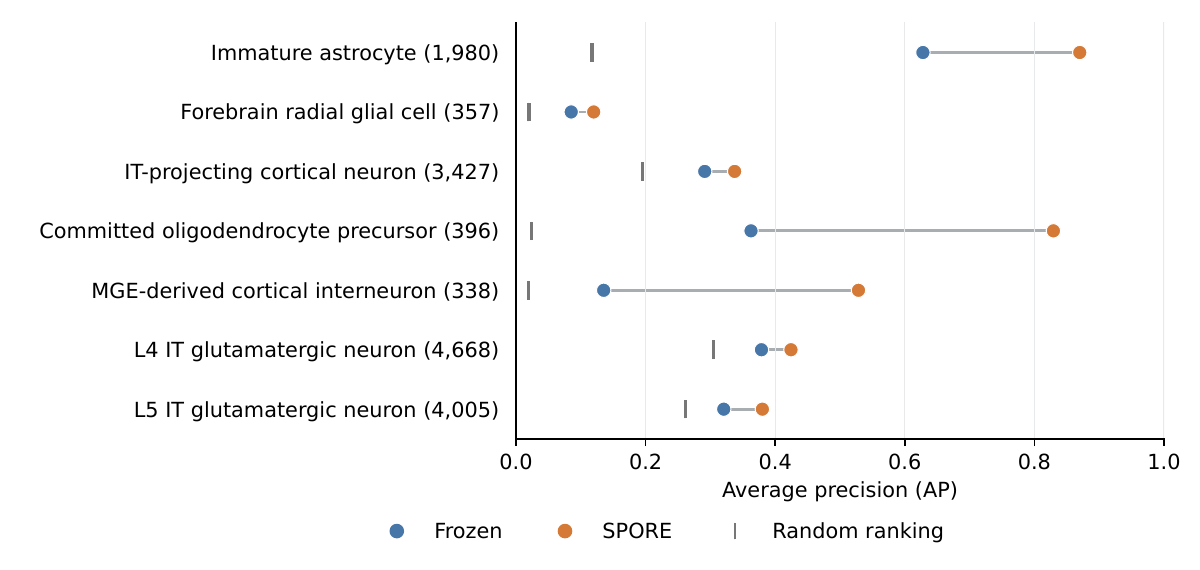}
\caption{\textbf{Cross-donor retrieval of cell types absent from global
post-training labels.} Mean query AP within each class for Frozen and
\spore{} Geneformer embeddings; parentheses show cell counts.
Queries retrieve cells exclusively from other donors using fixed cosine
similarity. Gray ticks indicate random-ranking expectations.
\spore{} improves retrieval across all seven evaluated cell types.
IT: intratelencephalic; MGE: medial ganglionic eminence.}
\label{ref-54}
\end{figure}

Retrieval mAP increases from 0.3146 to 0.4985
(Table~\ref{ref-55}), with gains in all seven
classes (Figure~\ref{ref-54}) and all six
donor-level class-macro summaries. These results show improved frozen-feature classification and direct
cross-donor retrieval for cell identities absent from global post-training
supervision.

\begin{table}[!htbp]

\centering
\caption{\textbf{Cross-donor retrieval using frozen Geneformer embeddings.}
Scores weight the seven classes equally. Fixed cosine ranking uses no
readout fitting; random ranking gives the expectation for the same
candidate pools.}
\label{ref-55}
\begin{tabular}{lrrr}
\toprule
Metric & Frozen & \spore{} & Random ranking \\
\midrule
Class-macro mAP & 0.3146 & 0.4985 & 0.1346 \\
Precision@10 & 0.5173 & 0.6370 & 0.1340 \\
Precision@50 & 0.4707 & 0.6042 & 0.1340 \\
\bottomrule
\end{tabular}
\end{table}
\FloatBarrier
\endgroup

\subsubsection{Cancer-Finder}\label{ref-56}
\begin{table}[!htbp]
\caption{Cancer-Finder AUROC across the four held-out tissue domains.}
\label{ref-57}
\centering\small
\begin{tabular}{@{}llrrrrr@{}}
\toprule
\textbf{Method} & \textbf{Setting} & \textbf{Blood} & \textbf{Bone} & \textbf{Brain} & \textbf{Eye} & \textbf{Mean} \\
\midrule
\textbf{Non-FM baseline} & task-specific & 0.596 & 0.542 & 0.848 & 0.952 & 0.735 \\
\midrule
\textbf{scGPT} & frozen & 0.474 & 0.615 & 0.506 & 0.624 & 0.555 \\
\textbf{scFoundation} & frozen & 0.664 & 0.675 & 0.906 & 0.979 & 0.806 \\
\midrule
\textbf{Geneformer} & frozen & 0.580 & 0.570 & 0.658 & 0.927 & 0.684 \\
 & \spore{} PT & 0.617 & 0.639 & 0.855 & 0.861 & \textbf{0.743} \\
\textbf{scCello} & frozen & 0.694 & 0.611 & 0.875 & 0.912 & 0.773 \\
 & \spore{} PT & 0.767 & 0.573 & 0.871 & 0.938 & \textbf{0.787} \\
\textbf{TEDDY-G 70M} & frozen & 0.670 & 0.602 & 0.741 & 0.925 & 0.734 \\
 & \spore{} PT & 0.654 & 0.608 & 0.805 & 0.925 & \textbf{0.748} \\
\textbf{UCE} & frozen & 0.756 & 0.564 & 0.921 & 0.948 & 0.797 \\
 & \spore{} PT & 0.820 & 0.649 & 0.768 & 0.961 & \textbf{0.799} \\
\textbf{TF-Sapiens} & frozen & 0.501 & 0.572 & 0.879 & 0.951 & 0.726 \\
 & \spore{} PT & 0.678 & 0.601 & 0.901 & 0.929 & \textbf{0.777} \\
\bottomrule
\end{tabular}
\end{table}

\subsubsection{Drug Sensitivity}\label{ref-58}
\begin{table}[!htbp]
\caption{Drug Sensitivity AUC for four compounds. Macro average is reported across compounds.}
\label{ref-59}
\centering\small
\setlength{\tabcolsep}{3.1pt}
\begin{tabular}{@{}llrrrrr@{}}
\toprule
\textbf{Method} & \textbf{Setting} & \textbf{Sorafenib} & \textbf{NVP-TAE684} & \textbf{PLX4720\_451Lu} & \textbf{Etoposide} & \textbf{Macro avg.} \\
\midrule
\textbf{Non-FM baseline} & task-specific & 0.597 & 0.807 & 0.455 & 0.665 & 0.631 \\
\midrule
\textbf{scGPT} & frozen & 0.975 & 0.900 & 0.693 & 0.603 & 0.793 \\
\textbf{scFoundation} & frozen & 0.858 & 0.589 & 0.790 & 0.665 & 0.726 \\
\midrule
\textbf{Geneformer} & frozen & 0.593 & 0.575 & 0.507 & 0.692 & 0.592 \\
 & \spore{} PT & 0.819 & 0.756 & 0.535 & 0.659 & \textbf{0.692} \\
\textbf{scCello} & frozen & 0.676 & 0.728 & 0.582 & 0.528 & 0.629 \\
 & \spore{} PT & 0.829 & 0.742 & 0.493 & 0.540 & \textbf{0.651} \\
\textbf{TEDDY-G 70M} & frozen & 0.743 & 0.889 & 0.544 & 0.423 & 0.650 \\
 & \spore{} PT & 0.860 & 0.918 & 0.616 & 0.607 & \textbf{0.750} \\
\textbf{UCE} & frozen & 0.461 & 0.700 & 0.560 & 0.467 & 0.547 \\
 & \spore{} PT & 0.488 & 0.565 & 0.507 & 0.532 & 0.523 \\
\textbf{TF-Sapiens} & frozen & 0.567 & 0.435 & 0.499 & 0.641 & 0.535 \\
 & \spore{} PT & 0.564 & 0.481 & 0.566 & 0.596 & \textbf{0.552} \\
\bottomrule
\end{tabular}
\end{table}

\FloatBarrier

\subsubsection{Gene-level Evaluation}\label{ref-60}
Both tables follow the shared model-level gene-interface protocol in
Appendix~\ref{ref-36}. UCE and TF-Sapiens retain the same native
fixed ESM-derived vectors in their frozen and \spore{} PT rows and do not use
GenePT alignment.

\phantomsection\label{ref-61}
\begin{table}[!htbp]
\caption{Tissue-specificity transfer performance, with task-vocabulary sizes shown
for reference.}
\label{ref-62}
\centering
\small
\setlength{\tabcolsep}{3.4pt}
\begin{tabular}{@{}llrrr@{}}
\toprule
\textbf{Method} & \textbf{Setting} & \textbf{Tissue acc.} & \textbf{Tissue macro-F1} & \textbf{Tissue genes} \\
\midrule
\textbf{Non-FM baseline} & task-specific & 0.353 & 0.309 & 292 \\
\midrule
\textbf{scGPT} & frozen & 0.769 & 0.770 & 294 \\
\textbf{scFoundation} & frozen & 0.319 & 0.310 & 295 \\
\midrule
\textbf{Geneformer} & frozen & 0.803 & 0.799 & 292 \\
 & \spore{} PT & \textbf{0.814} & \textbf{0.813} & 292 \\
\textbf{scCello} & frozen & 0.613 & 0.614 & 298 \\
 & \spore{} PT & \textbf{0.633} & \textbf{0.632} & 298 \\
\textbf{TEDDY-G 70M} & frozen & 0.576 & 0.577 & 292 \\
 & \spore{} PT & \textbf{0.627} & \textbf{0.632} & 291 \\
\textbf{UCE} & frozen & 0.563 & 0.554 & 294 \\
 & \spore{} PT & 0.563 & 0.554 & 294 \\
\textbf{TF-Sapiens} & frozen & 0.525 & 0.527 & 293 \\
 & \spore{} PT & 0.525 & 0.527 & 293 \\
\bottomrule
\end{tabular}
\end{table}

\FloatBarrier

\phantomsection\label{ref-63}
\begin{table}[!htbp]
\caption{UGRN AUPRC for the complete 19 non-hESC Net$\times$Data endpoint
matrix across all displayed frozen and \spore{} PT conditions. The AVG row
reports the unweighted macro across endpoints.}
\label{ref-64}
\centering\small
\setlength{\tabcolsep}{4pt}
\scriptsize
\setlength{\tabcolsep}{1pt}
\begin{tabular}{@{}ll*{14}{c}@{}}
\toprule

& &
\multicolumn{1}{c}{scGPT}
& \multicolumn{1}{c}{scFoundation}
& \multicolumn{2}{c}{Geneformer}
& \multicolumn{2}{c}{scCello}
& \multicolumn{2}{c}{TEDDY-G 70M}
& \multicolumn{2}{c}{UCE}
& \multicolumn{2}{c}{TF-Sapiens} \\

\cmidrule(lr){3-3}
\cmidrule(lr){4-4}
\cmidrule(lr){5-6}
\cmidrule(lr){7-8}
\cmidrule(lr){9-10}
\cmidrule(lr){11-12}
\cmidrule(lr){13-14}

\textbf{Net} & \textbf{Data}
& Frozen & Frozen
& Frozen & \spore{} PT
& Frozen & \spore{} PT
& Frozen & \spore{} PT
& Frozen & \spore{} PT
& Frozen & \spore{} PT \\

\midrule

\multirow{6}{*}{\textbf{STR}}
& hHEP & 0.739 & 0.657 & 0.742 & 0.743
& 0.719 & 0.721
& 0.740 & 0.732
& 0.792 & 0.792
& 0.794 & 0.794 \\

& mDC & 0.635 & 0.593 & 0.655 & 0.650
& 0.661 & 0.660
& 0.635 & 0.650
& 0.753 & 0.753
& 0.760 & 0.760 \\

& mESC & 0.697 & 0.632 & 0.673 & 0.676
& 0.699 & 0.698
& 0.692 & 0.689
& 0.751 & 0.751
& 0.776 & 0.776 \\

& mH-E & 0.764 & 0.636 & 0.758 & 0.762
& 0.716 & 0.726
& 0.775 & 0.778
& 0.809 & 0.809
& 0.795 & 0.795 \\

& mH-G & 0.798 & 0.644 & 0.768 & 0.775
& 0.751 & 0.741
& 0.790 & 0.792
& 0.822 & 0.822
& 0.811 & 0.811 \\

& mH-L & 0.755 & 0.652 & 0.775 & 0.775
& 0.758 & 0.753
& 0.795 & 0.815
& 0.871 & 0.871
& 0.861 & 0.861 \\

\midrule

\multirow{6}{*}{\textbf{NSP}}
& hHEP & 0.596 & 0.543 & 0.596 & 0.590
& 0.569 & 0.572
& 0.590 & 0.580
& 0.633 & 0.633
& 0.633 & 0.633 \\

& mDC & 0.600 & 0.549 & 0.593 & 0.595
& 0.582 & 0.583
& 0.594 & 0.604
& 0.682 & 0.682
& 0.693 & 0.693 \\

& mESC & 0.641 & 0.585 & 0.629 & 0.628
& 0.619 & 0.619
& 0.635 & 0.639
& 0.666 & 0.666
& 0.675 & 0.675 \\

& mH-E & 0.675 & 0.572 & 0.675 & 0.672
& 0.618 & 0.619
& 0.666 & 0.677
& 0.706 & 0.706
& 0.700 & 0.700 \\

& mH-G & 0.689 & 0.591 & 0.682 & 0.674
& 0.624 & 0.620
& 0.676 & 0.700
& 0.718 & 0.718
& 0.717 & 0.717 \\

& mH-L & 0.667 & 0.575 & 0.683 & 0.661
& 0.583 & 0.583
& 0.639 & 0.647
& 0.649 & 0.649
& 0.696 & 0.696 \\

\midrule

\textbf{L/G} & mESC
& 0.602 & 0.551 & 0.582 & 0.575
& 0.559 & 0.560
& 0.597 & 0.581
& 0.590 & 0.590
& 0.581 & 0.581 \\

\midrule

\multirow{6}{*}{\textbf{SPC}}
& hHEP & 0.616 & 0.606 & 0.613 & 0.624
& 0.594 & 0.596
& 0.599 & 0.609
& 0.577 & 0.577
& 0.606 & 0.606 \\

& mDC & 0.545 & 0.538 & 0.510 & 0.505
& 0.508 & 0.510
& 0.526 & 0.527
& 0.560 & 0.560
& 0.542 & 0.542 \\

& mESC & 0.689 & 0.695 & 0.691 & 0.695
& 0.697 & 0.696
& 0.688 & 0.686
& 0.697 & 0.697
& 0.697 & 0.697 \\

& mH-E & 0.726 & 0.754 & 0.777 & 0.767
& 0.797 & 0.790
& 0.771 & 0.763
& 0.721 & 0.721
& 0.740 & 0.740 \\

& mH-G & 0.746 & 0.770 & 0.796 & 0.790
& 0.816 & 0.816
& 0.763 & 0.755
& 0.718 & 0.718
& 0.740 & 0.740 \\

& mH-L & 0.676 & 0.670 & 0.661 & 0.648
& 0.696 & 0.689
& 0.683 & 0.687
& 0.649 & 0.649
& 0.677 & 0.677 \\

\midrule

\multicolumn{2}{c}{\textbf{AVG}}
& \textbf{0.677}
& \textbf{0.622}
& \textbf{0.677}
& \textbf{0.675}
& \textbf{0.661}
& \textbf{0.661}
& \textbf{0.676}
& \textbf{0.680}
& \textbf{0.703}
& \textbf{0.703}
& \textbf{0.710}
& \textbf{0.710} \\

\bottomrule
\end{tabular}
\end{table}

\FloatBarrier

\begin{figure}[!htbp]
\centering
\includegraphics[width=0.6\linewidth]{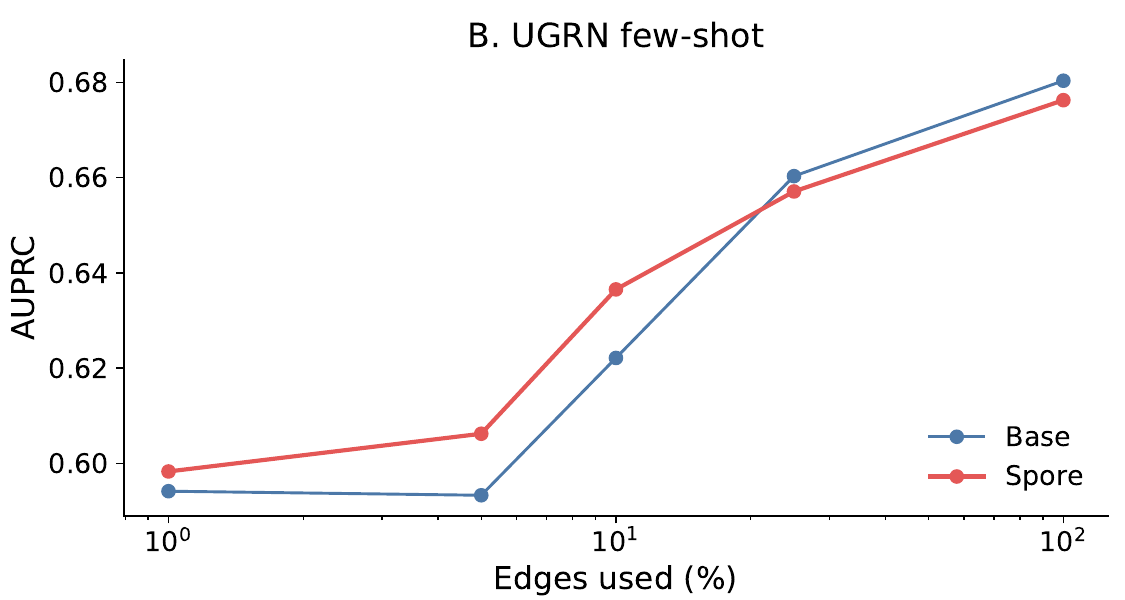}
\caption{\textbf{UGRN label-availability diagnostic for matched Geneformer
representations.} Macro AUPRC is averaged over 18 coverage-matched
\texttt{non\_hESC} endpoints (150{,}207 evaluation edges, seed 42).
\spore{} improves transfer at $1$--$10\%$ labeled edges and is near parity or
slightly lower at $25$--$100\%$.}
\label{ref-65}
\end{figure}

\paragraph{UGRN label-availability diagnostic.}
Figure~\ref{ref-65} evaluates the matched Geneformer
representations across the full label-efficiency curve. \spore{} improves
macro AUPRC by $+0.004$, $+0.013$, and $+0.014$ at $1$, $5$, and $10\%$
labeled edges, respectively, and is near parity or slightly lower at
$25$--$100\%$ ($-0.003$ and $-0.004$). Within this coverage-matched
diagnostic, the representation difference is therefore most favorable in the
low-label regime and narrows as more training edges are observed.

\FloatBarrier

\subsubsection{Perturbation Prediction}\label{ref-66}
\begin{table}[!htbp]
\caption{PertEval-scFM Norman\_1 results. Entries are mean test MSE at seven displayed SPECTRA split fractions. AUSPC and $\Delta$AUSPC are reported in $10^{-2}$; $\Delta$AUSPC is relative to the parameter-free mean baseline.}
\label{ref-67}
\centering
\scriptsize
\setlength{\tabcolsep}{2.7pt}
\begin{tabular}{@{}ll*{7}{c}cc@{}}
\toprule
& & \multicolumn{7}{c}{\textbf{Test MSE} $\downarrow$} & & \\
\cmidrule(lr){3-9}
\textbf{Method} & \textbf{Setting} & \textbf{$S$ 0.1} & \textbf{$S$ 0.2} & \textbf{$S$ 0.3} & \textbf{$S$ 0.4} & \textbf{$S$ 0.5} & \textbf{$S$ 0.6} & \textbf{$S$ 0.7} & \shortstack{\textbf{AUSPC}\\\textbf{($10^{-2}$) $\downarrow$}} & \shortstack{\textbf{$\Delta$AUSPC}\\\textbf{($10^{-2}$) $\uparrow$}} \\
\midrule
Mean baseline & reference & 0.06050 & 0.05809 & 0.06904 & 0.07248 & 0.06353 & 0.07974 & 0.09125 & 4.7850 & 0.0000 \\
\textbf{Non-FM baseline} & task-specific & 0.05966 & 0.05793 & 0.06714 & 0.06967 & 0.06275 & 0.07727 & 0.09116 & 4.6927 & 0.0923 \\
\midrule
\textbf{scGPT} & frozen & 0.05953 & 0.05794 & 0.06785 & 0.07086 & 0.06322 & 0.07997 & 0.09199 & 4.7462 & 0.0388 \\
\textbf{scFoundation} & frozen & 0.05955 & 0.05811 & 0.06784 & 0.07023 & 0.06265 & 0.07743 & 0.09126 & 4.7073 & 0.0777 \\
\midrule
\textbf{Geneformer} & frozen & 0.05963 & 0.05818 & 0.06890 & 0.07351 & 0.06542 & 0.08213 & 0.09450 & 4.8429 & -0.0579 \\
 & \spore{} PT & 0.05959 & 0.05798 & 0.06842 & 0.07256 & 0.06498 & 0.08173 & 0.09364 & 4.8134 & -0.0284 \\
\textbf{scCello} & frozen & 0.05956 & 0.05793 & 0.06806 & 0.07202 & 0.06467 & 0.08143 & 0.09363 & 4.7975 & -0.0125 \\
 & \spore{} PT & 0.05955 & 0.05792 & 0.06805 & 0.07192 & 0.06460 & 0.08138 & 0.09360 & 4.7947 & -0.0097 \\
\textbf{TEDDY-G 70M} & frozen & 0.05968 & 0.05830 & 0.06904 & 0.07308 & 0.06473 & 0.08152 & 0.09649 & 4.8377 & -0.0527 \\
 & \spore{} PT & 0.05934 & 0.05781 & 0.06814 & 0.07215 & 0.06448 & 0.08111 & 0.09332 & 4.7879 & -0.0029 \\
\textbf{UCE} & frozen & 0.05951 & 0.05795 & 0.06779 & 0.07019 & 0.06267 & 0.07792 & 0.09101 & 4.7080 & 0.0770 \\
 & \spore{} PT & 0.05930 & 0.05779 & 0.06757 & 0.07006 & 0.06262 & 0.07783 & 0.09108 & 4.6985 & 0.0865 \\
\textbf{TF-Sapiens} & frozen & 0.05831 & 0.05724 & 0.06572 & 0.06830 & 0.06258 & 0.07672 & 0.09123 & 4.6326 & 0.1524 \\
 & \spore{} PT & 0.05829 & 0.05722 & 0.06554 & 0.06818 & 0.06252 & 0.07684 & 0.09118 & 4.6292 & 0.1558 \\
\bottomrule
\end{tabular}
\end{table}

\FloatBarrier

\subsection{Representation Analyses}\label{ref-68}

This section provides the exact numerical ledger for the two panels of
Figure~\ref{ref-7}, followed by one auxiliary control
for biology-versus-assay accessibility under a matched interface.

\subsubsection{Numerical Results for
Figure~\ref{ref-7}}
\begin{table}[!htbp]
\caption{\textbf{Exact numerical results for the matched Geneformer
representation analyses in Figure~\ref{ref-7}.}
All Cancer entries use the frozen linear-probe protocol of Figure~\ref{ref-7}B and
report mean $\pm$ SD across four held-out domains. The 100\% point denotes
using all available downstream training labels under this linear-probe
protocol and is therefore not the same endpoint as the task-specific
Cancer-Finder readout in Table~\ref{ref-6}. Ontology geometry is
the macro Spearman $\rho$ across 39 tissue strata under the indicated matched
readout interface.}
\label{ref-69}
\centering\small
\begin{tabular}{@{}lccc@{}}
\toprule
\multicolumn{4}{@{}l}{\textit{A. Label-efficient Cancer linear probe (AUROC)}} \\
\addlinespace[2pt]
\textbf{Labels} & \textbf{Frozen} & \textbf{\spore{}} & \textbf{$\Delta$} \\
\midrule
1\%   & $0.691 \pm 0.136$ & $0.746 \pm 0.138$ & +0.055 \\
5\%   & $0.712 \pm 0.159$ & $0.755 \pm 0.146$ & +0.043 \\
10\%  & $0.734 \pm 0.156$ & $0.754 \pm 0.153$ & +0.020 \\
25\%  & $0.731 \pm 0.164$ & $0.744 \pm 0.166$ & +0.013 \\
100\% & $0.711 \pm 0.169$ & $0.725 \pm 0.165$ & +0.014 \\
\addlinespace[5pt]
\multicolumn{4}{@{}l}{\textit{B. Cross-dataset ontology geometry}} \\
\addlinespace[2pt]
\textbf{Readout interface} & \textbf{Frozen $\rho$} & \textbf{\spore{} $\rho$} & \textbf{$\Delta$} \\
\midrule
First token & 0.2552 & 0.3857 & +0.1305 \\
Mean pool   & 0.0754 & 0.0965 & +0.0211 \\
\bottomrule
\end{tabular}
\end{table}

Held-out AUROC is non-monotonic with label fraction for both Frozen and SPORE, with lower performance in the full-label setting. Domain-wise inspection shows that this behavior is shared across the two representations rather than being specific to post-training, consistent with variation in cross-domain generalization as the source training set expands.
\FloatBarrier

\subsubsection{Biology-versus-Assay Accessibility Control}
\begin{table}[!htbp]
\caption{\textbf{Matched biology-versus-assay accessibility control.}
Adjusted balanced accuracy is macro-averaged over five dataset-disjoint folds
after exact matching by Cell Ontology label, tissue, and disease/state. The
95\% confidence intervals are dataset-cluster bootstrap intervals for the
paired \spore{}--Frozen difference; both include zero. This control does not
establish causal removal of technical variation.}
\label{ref-70}
\centering\small
\begin{tabular}{@{}lcccc@{}}
\toprule
\textbf{Endpoint} & \textbf{Frozen} & \textbf{\spore{}} &
\textbf{$\Delta$ (95\% CI)} & \textbf{Datasets} \\
\midrule
Biology & 0.550 & 0.561 & $+0.012$ [$-0.026$, $+0.070$] & 123 \\
Assay   & 0.426 & 0.497 & $+0.071$ [$-0.017$, $+0.130$] & 162 \\
\bottomrule
\end{tabular}
\end{table}

\FloatBarrier

\subsection{Direct Cell-type Inference Audits}\label{ref-71}

Table~\ref{ref-72} reports the extended ID/OOD ontology-distance diagnostics
for the direct cell-type inference comparison.

\begin{table}[h]
\caption{Ontology-distance audit on the Direct Inference methods.
Error rate is strict-label error frequency; RSL is the asymmetric reference-side
diagnostic, LCAE is symmetric distance conditional on a strict error, and LCAA
is symmetric distance over all samples. Lower is better. ID contains 10,494
cells (10,493 available UCE predictions); OOD contains 10,500 cells.}
\label{ref-72}
\centering
\small
\setlength{\tabcolsep}{2pt}
\begin{tabular}{@{}lrrrrrrrr@{}}
\toprule
& \multicolumn{4}{c}{\textbf{Donor-held-out ID}} & \multicolumn{4}{c}{\textbf{Study-held-out OOD}} \\
\cmidrule(lr){2-5}\cmidrule(lr){6-9}
\textbf{Method} & \textbf{Error} & \textbf{RSL} & \textbf{LCAE} & \textbf{LCAA} & \textbf{Error} & \textbf{RSL} & \textbf{LCAE} & \textbf{LCAA} \\
\midrule
CellTypist & 0.3629 & 1.8288 & 2.7920 & 1.0132 & 0.5500 & 2.0710 & 3.7314 & 2.0523 \\
scTab--Linear & 0.3107 & 1.7359 & 2.8564 & 0.8874 & 0.5431 & 1.9455 & 3.3042 & 1.7947 \\
scTab--MLP & 0.2982 & 1.5714 & 2.7766 & 0.8279 & 0.5158 & 1.7661 & 3.3674 & 1.7370 \\
scTab--TabNet & 0.2952 & 1.7995 & 2.9303 & 0.8651 & 0.5202 & 2.0564 & 3.8482 & 2.0018 \\
HCE-scTab TabNet & 0.5495 & \textbf{0.4672} & 2.8874 & 1.5865 & 0.6817 & \textbf{1.1942} & 3.9444 & 2.6890 \\
\midrule
\spore{}--Geneformer & 0.3611 & 0.8155 & 2.9274 & 1.0570 & 0.5708 & 1.5949 & 3.4205 & 1.9523 \\
\spore{}--UCE & \textbf{0.1452} & 1.5814 & 3.1903 & \textbf{0.4634} & \textbf{0.4902} & 1.7853 & 3.1240 & \textbf{1.5313} \\
\spore{}--TF-Sapiens & 0.1921 & 0.7981 & \textbf{2.7515} & \underline{0.5286} & 0.5695 & 1.2426 & \textbf{2.9577} & \underline{1.6845} \\
\bottomrule
\end{tabular}
\end{table}

\FloatBarrier

\paragraph{Metric sensitivity to descendant-compatible errors.}
RSL and LCAE encode different error semantics. RSL assigns zero reference-side
distance when a strict-error prediction is a proper descendant of the
reference, whereas LCAE measures symmetric ontology displacement. HCE-scTab
has a higher fraction of descendant-of-reference strict errors than
\spore{}--TF-Sapiens in both ID and OOD evaluation
(Table~\ref{ref-73}). Because these errors
receive zero RSL by definition, the differences between RSL and LCAE reflect
their different treatment of descendant-compatible predictions.

\begin{table}[h]
\caption{Descendant-of-reference strict errors for HCE-scTab and
\spore{}--TF-Sapiens. Percentages use strict errors or all evaluated samples as
the denominator, respectively.}
\label{ref-73}
\centering
\setlength{\tabcolsep}{3pt}
\begin{tabular}{@{}llrrrr@{}}
\toprule
Split & Method & \shortstack{Strict\\errors} & \shortstack{Descendant\\errors} & \shortstack{Error\\share} & \shortstack{All-sample\\share} \\
\midrule
ID & HCE-scTab & 5,766 & 4,368 & 75.75\% & 41.62\% \\
ID & \spore{}--TF-Sapiens & 2,016 & 1,058 & 52.48\% & 10.08\% \\
OOD & HCE-scTab & 7,158 & 3,516 & 49.12\% & 33.49\% \\
OOD & \spore{}--TF-Sapiens & 5,980 & 2,434 & 40.70\% & 23.18\% \\
\bottomrule
\end{tabular}
\end{table}

\FloatBarrier

\begingroup

\paragraph{Ontology-only control on held-out studies.}
\label{ref-74}
We compare Frozen+AOSL, ontology-only, and Full \spore{}
on the same 10,500 cells from 11 study-disjoint datasets,
using an identical 375-class output space and direct annotation
protocol without target-study fitting. Frozen+AOSL trains
only the annotation head, ontology-only uses ontology
supervision for post-training, and Full \spore{} combines
all three semantic objectives. Accuracy and Macro-F1 require exact label
matches, while hAcc and hMacro-F1 accept valid descendant predictions.
Both macro-F1 metrics use the same fixed set of 56 reference classes.

\begin{table}[!htbp]

\centering
\caption{\textbf{Geneformer direct annotation on held-out
studies.} Paired differences and 95\% confidence intervals
compare Full \spore{} with ontology-only post-training.}
\label{ref-75}
\setlength{\tabcolsep}{4pt}
\begin{tabular}{@{}lrrrl@{}}
\toprule
Metric & Frozen+AOSL & Ontology-only & Full \spore{}
& \shortstack{Full $-$ Ontology-only\\(95\% CI)} \\
\midrule
hAcc & 0.5040 & 0.5825 & 0.6025
& $+0.0200\ [-0.0157,\,0.0579]$ \\
hMacro-F1 & 0.4136 & 0.5075 & 0.5030
& $-0.0045\ [-0.0234,\,0.0222]$ \\
Accuracy & 0.3253 & 0.4006 & 0.4292
& $+0.0287\ [-0.0215,\,0.0862]$ \\
Macro-F1 & 0.2711 & 0.3343 & 0.3658
& $+0.0315\ [0.0008,\,0.0492]$ \\
\bottomrule
\end{tabular}
\end{table}

Relative to Frozen+AOSL, Full \spore improves standard macro-F1 by $+0.0946$ (95\% paired study-bootstrap CI $[0.0461, 0.1107]$).

\paragraph{Paired study-bootstrap uncertainty.}
We obtain 95\% percentile intervals from 2,000 paired
bootstrap resamples of the 11 studies (seed 42), retaining
all cells and sampling multiplicities within each study.
Metrics use the fixed reference-label set. These intervals
reflect study-sampling uncertainty conditional on the
evaluated checkpoints, not post-training-seed variation.

\FloatBarrier
\endgroup

\subsection{Ablations, Scaling, and Sensitivity}\label{ref-76}

\begingroup

\subsubsection{Objective-Removal and Gradient Diagnostics}
\label{ref-77}

\paragraph{Objective-removal comparison.}
We compare the original Full \spore{} checkpoint, selected at step
6,500 by validation macro-F1, with three objective-removal checkpoints
at the same step. Each removal disables one supervision objective
while retaining the architecture and other training settings.

\begin{table}[!htbp]

\centering
\caption{\textbf{Geneformer objective-removal results.}
All metrics are higher-is-better.}
\label{ref-78}
\setlength{\tabcolsep}{5pt}
\begin{tabular}{lrrrr}
\toprule
Condition & Cell hAcc & Tissue accuracy & UGRN AUPRC & Cancer AUROC \\
\midrule
Full       & 0.822 & 0.814 & 0.675 & 0.743 \\
$-$Gene    & 0.810 & 0.783 & 0.675 & 0.744 \\
$-$Cell    & 0.771 & 0.810 & 0.677 & 0.721 \\
$-$Context & 0.807 & 0.797 & 0.676 & 0.741 \\
\bottomrule
\end{tabular}
\end{table}

Objective removal reveals task-dependent contributions:
Cell supervision has the largest effect on cell-type and cancer
performance, while both Gene and Context contribute to tissue
accuracy. Together with the single-branch results in Table~\ref{ref-11},
these findings show that an objective's contribution within joint
post-training need not mirror its standalone performance.

\paragraph{Local gradient interactions.}
At the Full checkpoint, we compute objective gradients across
32 fixed batches of 32 training cells (seed 42), with dropout
disabled and no parameter updates. GenePT row sampling uses
batch-indexed seeds (42 plus the batch index).
Pairwise cosines use shared BERT parameters for Cell--Context
and the gene-embedding table for Gene-related pairs.

Mean cosines are 0.1032, 0.000020, and $-0.000139$ for
Cell--Context, Cell--Gene, and Context--Gene, respectively,
with negative values in 8/32, 18/32, and 18/32 batches.
These results indicate weak positive Cell--Context alignment
and nearly orthogonal Gene-related gradients on average.

\begin{figure}[!ht]

\centering
\includegraphics[width=\linewidth]{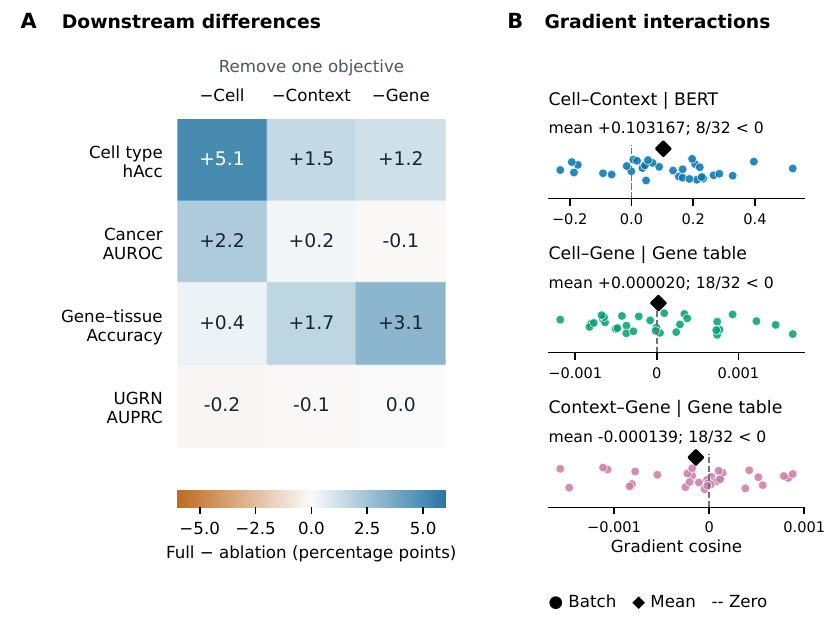}
\caption{\textbf{Geneformer supervision diagnostics.}
(A) Full-minus-removal performance differences from
Table~\ref{ref-78}, in percentage points;
positive values favor Full.
(B) Pairwise gradient-cosine distributions across 32 training
batches at the Full checkpoint. Cell--Context uses shared BERT
parameters; Gene-related pairs use the gene-embedding table.
Circles represent batches, black diamonds indicate means,
and dashed lines mark zero. Horizontal-axis scales differ
between parameter scopes.}
\label{ref-79}
\end{figure}
\FloatBarrier
\endgroup

\newpage
\subsubsection{Fixed-compute Data Scaling}\label{ref-80}
\begin{table}[htbp]
\caption{Fixed-compute post-training data efficiency on Geneformer. The $0\%$
row is the frozen reference; the nested post-training subsets use 2,000
optimizer steps with fixed validation and test partitions.}
\label{ref-81}
\begin{center}\small
\begin{tabular}{@{}lccc@{}}
\toprule
Fraction & \shortstack{Cell\\(hAcc) $\uparrow$} & \shortstack{Cancer\\(AUROC) $\uparrow$} & \shortstack{Drug sens.\\(AUC) $\uparrow$} \\
\midrule
0\% (Frozen) & 0.649 & 0.684 & 0.592 \\
1\% & 0.470 & 0.674 & 0.536 \\
3\% & 0.564 & 0.701 & 0.572 \\
10\% & 0.679 & 0.702 & 0.598 \\
30\% & 0.737 & 0.706 & 0.541 \\
100\% & 0.778 & 0.716 & 0.574 \\
\bottomrule
\end{tabular}

\end{center}
\end{table}

\FloatBarrier

\subsubsection{Post-training Hyperparameter Sensitivity}
\label{ref-82}

\begin{table}[h]
\caption{Geneformer post-training hyperparameter sensitivity (single seed, seed 37): one hyperparameter of the canonical SPORE configuration is varied at a time and the checkpoint is re-evaluated on the cell-type gate and the Cancer-Finder, Gene-Tissue, and UGRN tasks of the Experiment~1 downstream bundle. Cell-type reports hierarchy-compatible hAcc and hMacro-F1; Cancer-Finder reports the four-domain macro AUROC; tissue specificity reports the FRoGS Gene-Tissue macro-F1; UGRN reports the test-average mean AUPRC.}
\label{ref-83}
\centering\footnotesize
\setlength{\tabcolsep}{1.5pt}
\begin{tabular}{@{}llllrrrrr@{}}
\toprule
\shortstack{\textbf{Configuration}} & $\lambda_{\rm ctx}$ & \shortstack{$\lambda_{\rm gene}$\\max} & \shortstack{\textbf{Backbone}\\\textbf{LR}} & \shortstack{\textbf{Cell}\\hAcc} & \shortstack{\textbf{Cell}\\hMacro-F1} & \shortstack{\textbf{Cancer}\\AUROC} & \shortstack{\textbf{Tissue spec.}\\F1} & \shortstack{\textbf{UGRN}\\AUPRC} \\
\midrule
canonical & 0.1 & 0.05 & $2\times10^{-5}$ & 0.8215 & 0.4648 & 0.7429 & 0.8133 & 0.6750 \\
$\lambda_{\rm ctx}$ low & 0.05 & 0.05 & $2\times10^{-5}$ & 0.8221 & 0.4626 & 0.7415 & 0.8616 & 0.6742 \\
$\lambda_{\rm ctx}$ high & 0.2 & 0.05 & $2\times10^{-5}$ & 0.8221 & 0.4623 & 0.7426 & 0.8967 & 0.6762 \\
$\lambda_{\rm gene}$ max low & 0.1 & 0.025 & $2\times10^{-5}$ & 0.8219 & 0.4643 & 0.7428 & 0.8269 & 0.6753 \\
$\lambda_{\rm gene}$ max high & 0.1 & 0.1 & $2\times10^{-5}$ & 0.8225 & 0.4620 & 0.7428 & 0.8130 & 0.6754 \\
LR low & 0.1 & 0.05 & $1\times10^{-5}$ & 0.8093 & 0.4502 & 0.7237 & 0.8443 & 0.6780 \\
LR high & 0.1 & 0.05 & $4\times10^{-5}$ & 0.8313 & 0.4826 & 0.7496 & 0.8285 & 0.6786 \\
\bottomrule
\end{tabular}
\end{table}

The reported \spore{} configuration uses $\lambda_{\rm ctx}=0.1$,
$\lambda_{\rm gene}$ max $0.05$, and a backbone LR of $2\times10^{-5}$
(Appendix~\ref{ref-30}).
Table~\ref{ref-83} varies one of these quantities
at a time around the Geneformer configuration using a single post-training
seed, and re-evaluates cell-type transfer, Cancer-Finder, Gene--Tissue, and
UGRN under their standard downstream protocols
(Appendices~\ref{ref-33}, \ref{ref-34},
\ref{ref-37}, and \ref{ref-38}).

Across the seven variants, cell-type hAcc ranges from 0.8093 to 0.8313, Cancer-Finder AUROC from 0.7237 to 0.7496, and UGRN AUPRC from 0.6742 to 0.6786. Gene--Tissue performance varies more broadly (0.813--0.897), with the highest value obtained at the larger context weight. These results suggest relatively limited variation in cell-type, Cancer-Finder, and UGRN performance under the tested local configurations, while Gene--Tissue is more sensitive to the loss-weight settings.

\begingroup

\paragraph{Post-training seed reproducibility.}
\label{ref-84}
We evaluate three independent Geneformer global post-training runs
(seeds 37--39) using identical cell-type transfer and four-domain
Cancer-Finder protocols (Table~\ref{ref-85}).
Downstream readout settings are fixed across runs, including
the Cancer-Finder readout seed (0).

\begin{table}[!htbp]

\centering
\caption{\textbf{Geneformer post-training seed reproducibility.}
SD denotes the sample standard deviation across three post-training runs.}
\label{ref-85}
\begin{tabular}{lrrr}
\toprule
PT seed & \shortstack{Cell type\\hAcc} & \shortstack{Cell type\\hMacro-F1} & \shortstack{Cancer-Finder\\AUROC} \\
\midrule
37 & 0.8215 & 0.4648 & 0.7429 \\
38 & 0.8217 & 0.4635 & 0.7402 \\
39 & 0.8239 & 0.4719 & 0.7440 \\
\midrule
Mean $\pm$ SD & $0.8224 \pm 0.0013$ & $0.4667 \pm 0.0045$ & $0.7423 \pm 0.0019$ \\
\bottomrule
\end{tabular}
\end{table}

\endgroup

\FloatBarrier

\section{Extended Case Studies and Diagnostics}
\label{ref-86}

\subsection{Neocortex Regional-composition Case}
\label{ref-87}

\begin{figure}[htbp]
  \centering
  \includegraphics[width=0.95\textwidth]
  {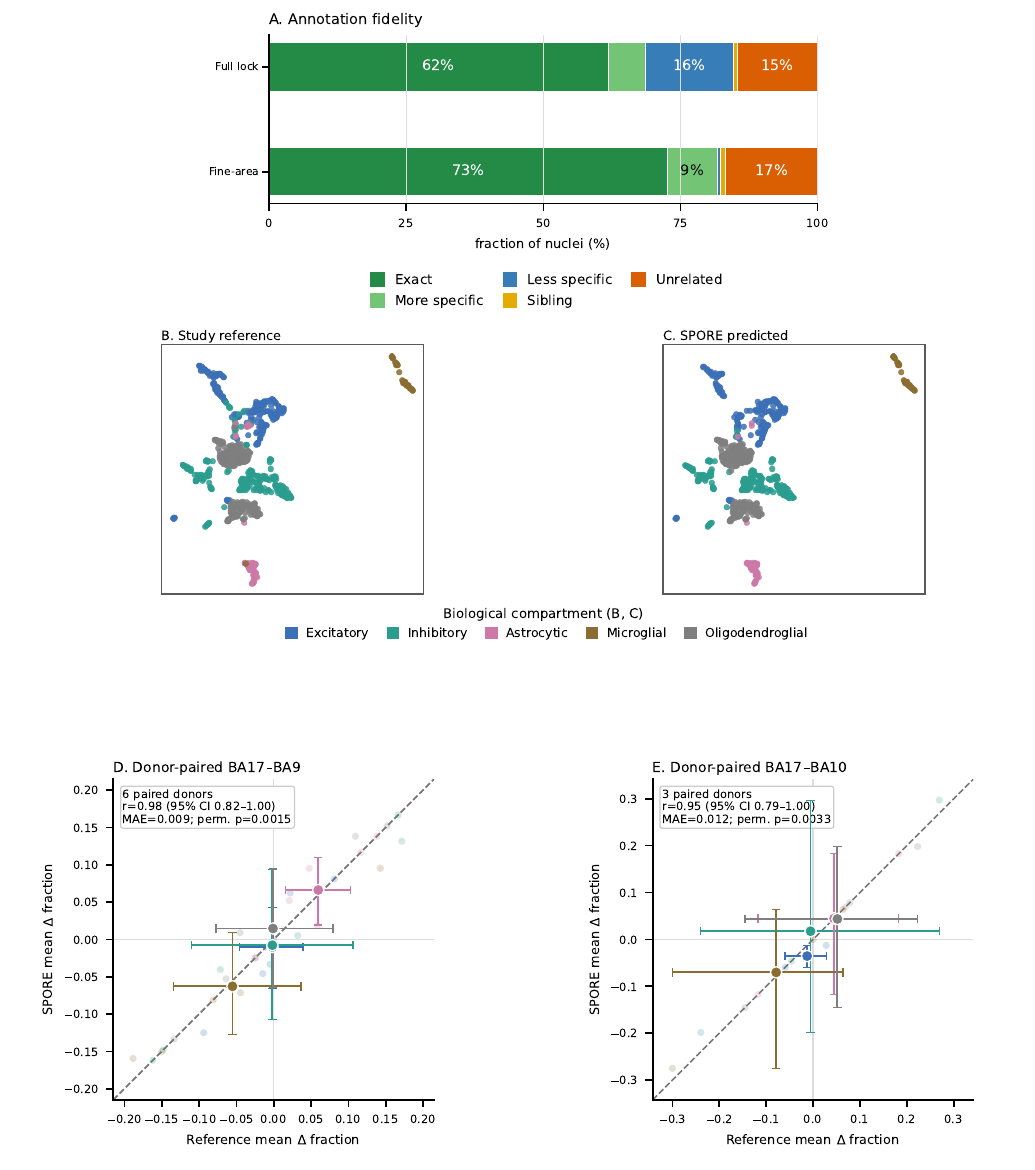}
  \caption{\textbf{Complete audit of the held-out neocortex regional case.}
  (A) Five-way ontology relationship between direct predictions and study
  labels in the full evaluation set and fine-area subset.
  (B--C) The same post-hoc UMAP layout colored by the five prespecified
  biological compartments derived from study reference labels (B) and
  \spore{} predictions (C). These projections are illustrative and are not
  used for quantitative inference.
  (D--E) Donor-paired BA17--BA9 and BA17--BA10 five-compartment contrasts
  with donor-bootstrap 95\% CIs. Permutation $p$ values shown in the figure use the within-donor
randomization procedure described above.}
  \label{ref-88}
\end{figure}

The main-text case study uses the held-out developing-human-neocortex study
of~\citet{neocortex}. The evaluation contains 1,000 nuclei from 27 donors.
Across the full set, 618 predictions are exact, 69 more specific, 159 less
specific, 8 sibling, and 146 unrelated to the reference label, corresponding
to strict accuracy $0.618$ and descendant-compatible accuracy $0.687$.

The regional analysis uses 699 nuclei from 13 donors with fine BA17/V1, BA9,
or BA10 labels. Within this subset, 508 predictions are exact, 63 more
specific, 4 less specific, 7 sibling, and 117 unrelated (strict accuracy
$0.727$; descendant-compatible accuracy $0.817$). Cell Ontology labels are
collapsed into five prespecified compartments: excitatory, inhibitory,
astrocytic, microglial, and oligodendroglial, with the last combining the
oligodendrocyte and oligodendrocyte-precursor branches.

Regional composition is compared within paired donors. For each donor and
compartment, we compute the BA17 fraction minus the comparison-region fraction
independently from the study annotations and the direct \spore{} annotations.
Pearson $r$ and MAE summarize agreement between the resulting paired
contrasts, with 95\% confidence intervals obtained by resampling paired donors.

As a complementary randomization diagnostic, direct-label compartment
assignments are permuted between the two regions within each donor while
preserving donor-level compartment totals and regional sample sizes.

\begin{table}[htbp]
\centering
\caption{\textbf{Paired regional-composition statistics for the held-out
neocortex case.}
Composition contrasts are five-compartment donor-paired means; $r$ and MAE
compare study-reference and \spore{} contrasts, with donor-bootstrap 95\% CIs.
The reported $p$ value is obtained from within-donor permutation of direct-label
compartment assignments between regions while preserving donor totals and
region sizes.}
\label{ref-89}

\small
\begin{tabular}{@{}lcccccc@{}}
\toprule
Region pair & Donors & Cells & $r$ (95\% CI) & MAE (95\% CI) & $p$ \\
\midrule
BA17--BA9
& 6 & 405
& 0.980 [0.823, 0.998]
& 0.009 [0.004, 0.020]
& 0.0015 \\
BA17--BA10
& 3 & 193
& 0.945 [0.795, 0.999]
& 0.012 [0.010, 0.016]
& 0.0033 \\
\bottomrule
\end{tabular}
\end{table}

The six BA17--BA9 paired donors are NIH-4341, NIH-4373, NIH-4458, NIH-5162,
NIH-5376, and NIH-5554. The three BA17--BA10 paired donors are NIH-1325,
NIH-1671, and NIH-4392.

Table~\ref{ref-90} reports the compartment-level
donor-paired contrasts and donor-bootstrap intervals used in the two
scatter panels.

\begin{table}[htbp]
\centering
\caption{\textbf{Compartment-level donor-paired contrasts for the unseen-neocortex case.}
  Each entry is the mean BA17-minus-comparison-area fraction difference with a
  donor-bootstrap 95\% CI. Reference and \spore{} values are computed from the
  same paired nuclei summarized in Table~\ref{ref-89}.}
\label{ref-90}
\small
\setlength{\tabcolsep}{3pt}
\begin{tabular}{@{}llcc@{}}
\toprule
Region pair & Compartment & Reference $\Delta$ (95\% CI) & \spore{} $\Delta$ (95\% CI) \\
\midrule
BA17--BA9 & Excitatory       & $-0.002$ [$-0.046$, $0.039$] & $-0.010$ [$-0.065$, $0.043$] \\
           & Inhibitory       & $-0.002$ [$-0.110$, $0.106$] & $-0.008$ [$-0.107$, $0.094$] \\
           & Astrocytic       & $ 0.060$ [$ 0.016$, $0.103$] & $ 0.066$ [$ 0.019$, $0.109$] \\
           & Microglial       & $-0.055$ [$-0.134$, $0.037$] & $-0.063$ [$-0.127$, $0.009$] \\
           & Oligodendroglial & $-0.001$ [$-0.077$, $0.079$] & $ 0.015$ [$-0.065$, $0.095$] \\
\midrule
BA17--BA10 & Excitatory       & $-0.013$ [$-0.060$, $0.028$] & $-0.035$ [$-0.060$, $-0.013$] \\
            & Inhibitory       & $-0.005$ [$-0.239$, $0.269$] & $ 0.017$ [$-0.198$, $0.297$] \\
            & Astrocytic       & $ 0.045$ [$-0.118$, $0.183$] & $ 0.045$ [$-0.118$, $0.183$] \\
            & Microglial       & $-0.079$ [$-0.300$, $0.064$] & $-0.070$ [$-0.275$, $0.064$] \\
            & Oligodendroglial & $ 0.052$ [$-0.145$, $0.223$] & $ 0.044$ [$-0.145$, $0.198$] \\
\bottomrule
\end{tabular}
\end{table}

At the compartment level, the reference and direct-annotation contrasts are
closely aligned for BA17--BA9, including the directions of the astrocytic and
microglial differences. BA17--BA10 shows a similar qualitative pattern but
has wider uncertainty because only three donors contribute paired
observations.

\FloatBarrier

\subsection{Low-accuracy OOD Annotation Case}
\label{ref-91}

\begin{figure}[!ht]
  \centering
  \includegraphics[width=\textwidth]
  {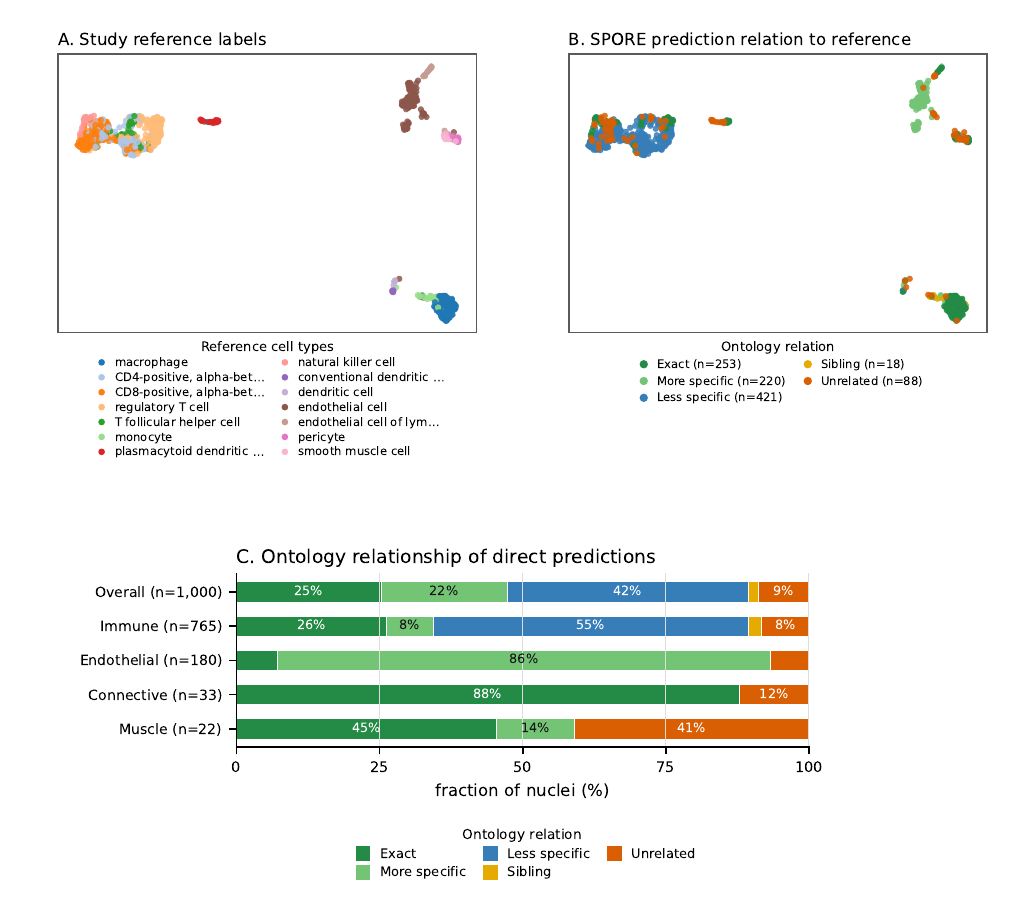}
  \caption{\textbf{Qualitative diagnostic of ontology-structured prediction
  errors in the large B-cell lymphoma study.}
  (A) The 1,000 nuclei colored by 14 reference labels.
  (B) The same UMAP colored by exact, more-specific, less-specific, sibling,
  or unrelated prediction--reference relations.
  (C) Their distribution overall and within four reference-lineage branches.
  The UMAP is display-only; reported shares are computed directly from the
  predictions.}
  \label{ref-92}
\end{figure}

We inspect the large B-cell lymphoma study with the lowest strict agreement
in the final study-disjoint OOD cohort~\citep{lbcl}. It contains 1,000
lymph-node nuclei profiled by 10x multiome with 14 Cell Ontology reference
labels. The frozen direct-inference interface annotates all nuclei without
target-specific fitting.

Figure~\ref{ref-92} decomposes the predictions into exact
(25.3\%), more-specific descendant (22.0\%), less-specific ancestor (42.1\%),
sibling (1.8\%), and unrelated (8.8\%) relations. Much of the strict error is
therefore hierarchical rather than unrelated: immune references are frequently
mapped to broader T-cell categories, whereas some endothelial references are
mapped to more specific vessel subtypes. A separate name-based audit flags
51 of 220 descendant predictions with an explicit organ-restricted modifier
inconsistent with the lymph-node source. This diagnostic resolves how strict
annotation errors are distributed across ontology relations.

\FloatBarrier
\begingroup

\subsection{Continuous Differentiation Structure}
\label{ref-93}
We evaluate continuous differentiation structure in the original Frozen and
\spore{}-post-trained Geneformer checkpoints using the Oetjen erythroid
cohort~\citep{oetjen} from the human immune-cell benchmark~\citep{scib}. The fixed cohort
contains all 2,629 cells with the benchmark's reference diffusion pseudotime
(DPT), spanning samples A, P, and U and four annotated populations:
HSPCs, megakaryocyte progenitors, erythroid progenitors, and erythrocytes.

Both checkpoints use identical inputs and attention-masked
mean representations from the penultimate hidden layer.
We construct a 15-neighbor Euclidean graph for each representation
and apply the scIB trajectory-conservation procedure,
including its root-selection rule.
The score is $(\rho+1)/2$, where $\rho$ is the Spearman correlation
between reference and embedding-derived pseudotime.
We report the equal-weight mean across samples and
the pooled score across all cells.

\begin{figure}[!htbp]
\centering
\includegraphics[width=\textwidth]{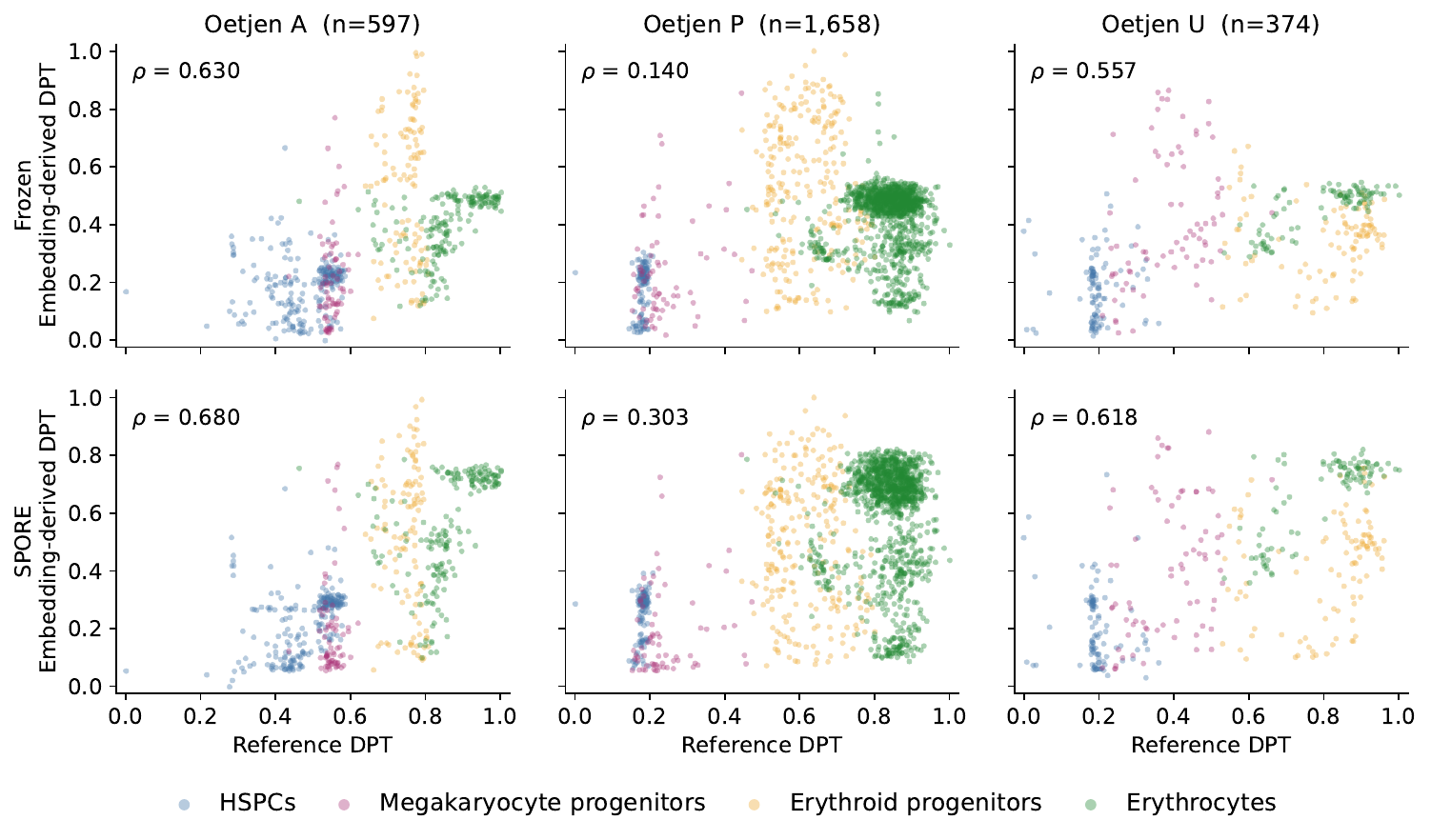}

\caption{\textbf{Continuous differentiation ordering in the Oetjen cohort.}
Reference versus embedding-derived DPT across three sample-batches. Rows
show Frozen and \spore; colors indicate the original cell annotations.
Panels report Spearman $\rho$; corresponding rescaled conservation scores
are given in Table~\ref{ref-95}.}
\label{ref-94}
\end{figure}

Trajectory conservation improves in all three samples
(Table~\ref{ref-95}). Both representations retain
all 2,629 cells in a single connected component, with finite inferred DPT
for every cell. Figure~\ref{ref-94} shows reference–inferred
DPT agreement across all three samples.

\begin{table}[!htbp]
\centering

\caption{\textbf{Geneformer trajectory conservation in the Oetjen cohort.}
Scores are rescaled Spearman correlations $(\rho+1)/2$.
The sample mean weights the three sample-batches equally;
individual sample scores are also reported. Higher is better.}
\label{ref-95}
\begin{tabular}{lrrr}
\toprule
Evaluation & Cells & Frozen & \spore \\
\midrule
Mean across 3 samples & 2,629 & 0.7212 & 0.7668 \\
All cells pooled & 2,629 & 0.6943 & 0.7583 \\
\midrule
Sample A & 597 & 0.8151 & 0.8401 \\
Sample P & 1,658 & 0.5701 & 0.6513 \\
Sample U & 374 & 0.7784 & 0.8091 \\
\bottomrule
\end{tabular}
\end{table}
\FloatBarrier

\endgroup

\begingroup

\subsection{Cross-platform Evaluation on Smart-Seq2}
\label{ref-96}
We evaluate the original Frozen and \spore{} Geneformer checkpoints
on Smart-Seq2 human fetal hematopoiesis from
\citet{ranzoni2021hematopoiesis}.
The selected HSC/MPP--MEMP--erythroid lineage contains
2,070 cells from 15 donors.

For frozen-feature cell-type classification, we use identical
five-class MLP readouts in leave-one-donor-out evaluation.
Each fold holds out one test donor and one fixed validation donor,
with the remaining 13 donors used for training.
The 256--512--5 MLP is trained for 20 epochs, using the final
epoch and a fixed readout seed (13).
We report standard macro-F1 and accuracy from pooled held-out
predictions across all donors.

\begin{table}[!htbp]
\centering

\caption{\textbf{Frozen-feature classification on Smart-Seq2.}
Both checkpoints use the same donor-held-out five-class evaluation.
Higher is better.}
\label{ref-97}
\begin{tabular}{lrr}
\toprule
Metric & Frozen & \spore{} \\
\midrule
Standard macro-F1 & 0.4773 & 0.5141 \\
Accuracy & 0.7585 & 0.7821 \\
\bottomrule
\end{tabular}
\end{table}

For trajectory conservation, we use the authors' saved continuous
DPT reference and the fixed evaluation protocol described in
Appendix~\ref{ref-93}.
To reduce instability in within-sample correlations, we require
at least 30 cells and three distinct reference DPT values per sample.
This prespecified rule retains 11 samples (2,021 cells);
all 2,070 cells remain in the pooled evaluation.

\begin{table}[!ht]
\centering

\caption{\textbf{Geneformer trajectory conservation on Smart-Seq2.}
Scores are rescaled Spearman correlations $(\rho+1)/2$.
Sample means weight samples equally; pooled scores use all cells.
Higher is better.}
\label{ref-98}
\begin{tabular}{lrr}
\toprule
Aggregation & Frozen & \spore{} \\
\midrule
Mean across 11 eligible samples & 0.5633 & 0.5690 \\
Mean across all 15 samples & 0.5390 & 0.5399 \\
All cells pooled & 0.6911 & 0.7118 \\
\bottomrule
\end{tabular}
\end{table}

\newpage
\begin{figure}[!htbp]
\centering
\includegraphics[width=\textwidth]{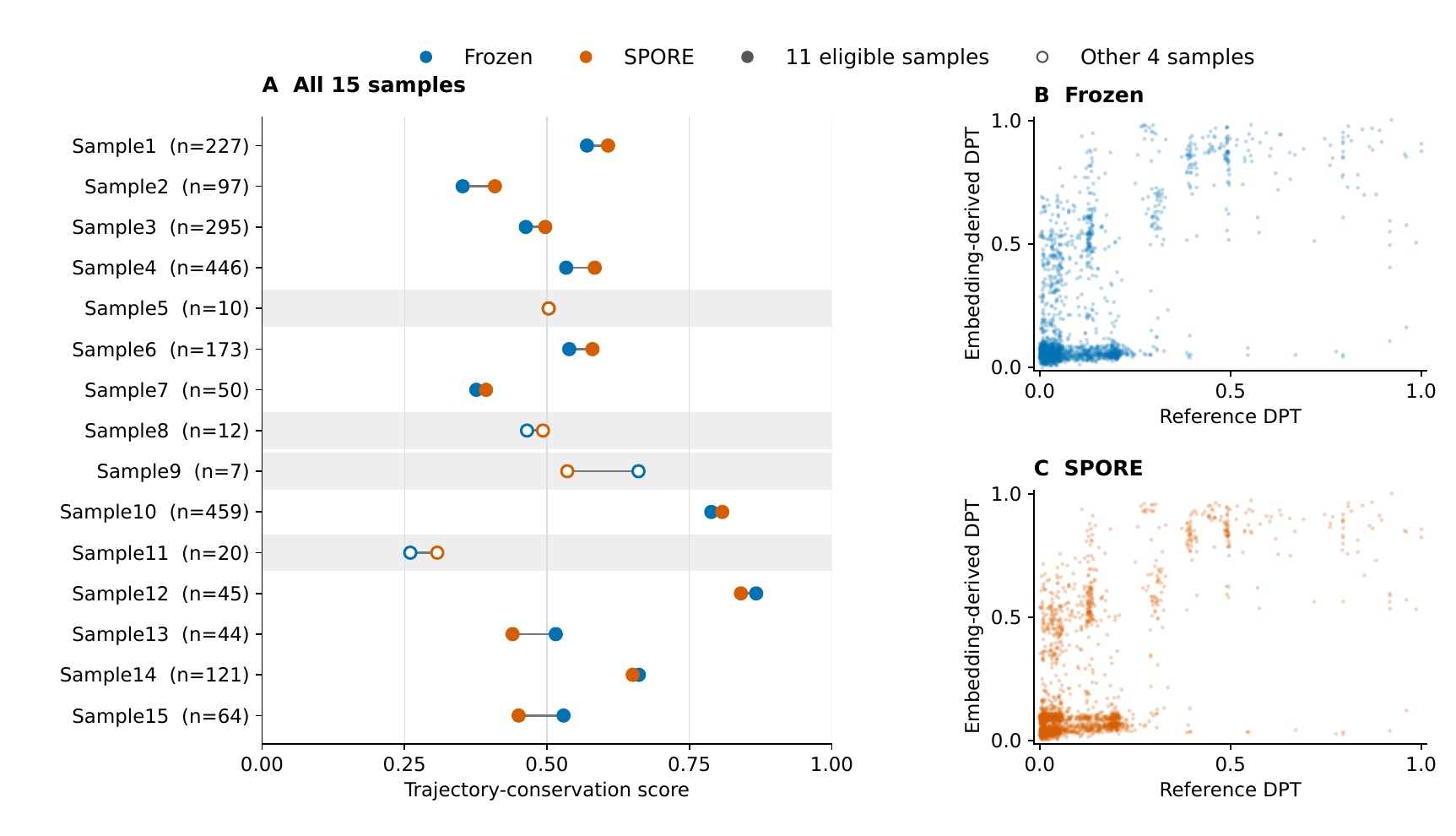}

\caption{\textbf{Developmental trajectory conservation on Smart-Seq2.}
(A) Paired scores for all 15 samples; filled markers indicate
the 11 samples included in the primary macro.
(B--C) Reference versus embedding-derived DPT for all 2,070 cells
under Frozen and \spore{}, respectively.}
\label{ref-99}
\end{figure}
Frozen-feature classification improves on both metrics, while
trajectory conservation is maintained or modestly improved.
Both checkpoints retain all cells in one connected component
with finite inferred DPT.
Figure~\ref{ref-99} shows the
sample-level comparisons and reference--inferred trajectories.

\FloatBarrier

\endgroup

\end{document}